%% file: content-arxiv.tex
\documentclass[10pt,twocolumn,letterpaper]{article}

\usepackage[pagenumbers]{cvpr} 

\usepackage{abbrv}
\usepackage[dvipsnames]{xcolor}
\usepackage{url}
\usepackage{tikz}
\usepackage{comment}
\usepackage{amsthm}
\usepackage{amsmath,amssymb,bbm}
\usepackage{colortbl}
\usepackage{epsfig}
\usepackage{caption}
\usepackage{soul}
\usepackage[utf8]{inputenc}
\usepackage{listings}
\usepackage[T1]{fontenc}
\usepackage{booktabs}
\usepackage{amsfonts}
\usepackage{nicefrac}
\usepackage{microtype}
\usepackage{threeparttable}
\usepackage{algorithm-mine}
\usepackage{numprint}
\usepackage{siunitx}
\usepackage{etoolbox}
\usepackage{cancel}
\newcommand{\ubold}{\fontseries{b}\selectfont}
\robustify\ubold
\usepackage{wrapfig}
\usepackage{algpseudocode}
\usepackage[skip=2pt,font=footnotesize,labelfont=footnotesize]{subcaption}
\usepackage{pifont}
\usepackage{lineno}
\usepackage{array,multirow,graphicx}
\usepackage{tabularx}
\usepackage{listings}
\usepackage[para]{footmisc}
\usepackage{adjustbox}

\usepackage[accsupp]{axessibility}
\usepackage{pgfplots}
\lstdefinelanguage{json}{
    basicstyle=\normalfont\ttfamily,
    numbers=left,
    numberstyle=\scriptsize,
    stepnumber=1,
    numbersep=8pt,
    showstringspaces=false,
    breaklines=true,
    frame=lines,
    backgroundcolor=\color{background},
    literate=
     *{0}{{{\color{numb}0}}}{1}
      {1}{{{\color{numb}1}}}{1}
      {2}{{{\color{numb}2}}}{1}
      {3}{{{\color{numb}3}}}{1}
      {4}{{{\color{numb}4}}}{1}
      {5}{{{\color{numb}5}}}{1}
      {6}{{{\color{numb}6}}}{1}
      {7}{{{\color{numb}7}}}{1}
      {8}{{{\color{numb}8}}}{1}
      {9}{{{\color{numb}9}}}{1}
      {:}{{{\color{punct}{:}}}}{1}
      {,}{{{\color{punct}{,}}}}{1}
      {\{}{{{\color{delim}{\{}}}}{1}
      {\}}{{{\color{delim}{\}}}}}{1}
      {[}{{{\color{delim}{[}}}}{1}
      {]}{{{\color{delim}{]}}}}{1},
}

\pgfplotsset{compat=1.18}

\input{preamble}

\definecolor{cvprblue}{rgb}{0.21,0.49,0.74}
\usepackage[pagebackref,breaklinks,colorlinks,allcolors=cvprblue]{hyperref}
\definecolor{dgrbg}{RGB}{238,245,243}
\definecolor{keyword}{rgb}{.224,.451,.686}
\definecolor{tabhighlight}{HTML}{e5e5e5}
\definecolor{lightblue}{rgb}{0.63, 0.79, 0.95}
\definecolor{babypink}{rgb}{0.96, 0.76, 0.76}
\definecolor{skyblue}{rgb}{0.53, 0.81, 0.92}
\definecolor{wheat}{rgb}{0.96, 0.87, 0.7}
\definecolor{delim}{RGB}{20,105,176}
\colorlet{punct}{red!60!black}
\colorlet{numb}{magenta!60!black}

\newcommand{\findingone}[1]{\textcolor{WildStrawberry}{#1}}
\newcommand{\findingtwo}[1]{\textcolor{OliveGreen}{#1}}
\newcommand{\findingtri}[1]{\textcolor{Purple}{#1}}

\newcommand{\cmark}{\textcolor{OliveGreen}{\ding{51}}}
\newcommand{\xmark}{\textcolor{BrickRed}{\ding{55}}}

\def\paperID{28616} 
\def\confName{CVPR}
\def\confYear{2027}

\title{PerFact: Grounding Perceptual Facts for Compositional Video Reasoning}

\author{
Thanh-Nhan Vo$^{1}$,
Trong-Thuan Nguyen$^{1}$,
Pha Nguyen$^{2}$, \\
Trung-Hoang Le$^{1}$,
Tam V. Nguyen$^{3}$,
Minh-Triet Tran$^{1}$ \\[3pt]
{\normalsize $^{1}$University of Science, VNU-HCM \quad
$^{2}$Amazon Web Services \quad
$^{3}$University of Dayton} \\[5pt]
{\footnotesize\ttfamily\color{black!65} vtnhan@selab.hcmus.edu.vn \quad ntthuan@ailab.hcmus.edu.vn \quad nganhpha.hcmus@gmail.com} \\
{\footnotesize\ttfamily\color{black!65} lthoang@hcmus.edu.vn \quad tamnguyen@udayton.edu \quad tmtriet@fit.hcmus.edu.vn}
}

\begin{document}

\twocolumn[{
 \renewcommand\twocolumn[1][]{#1}%
 \maketitle
 \begin{center}
 \centering
 \captionsetup{type=figure}
\includegraphics[width=.9\linewidth]{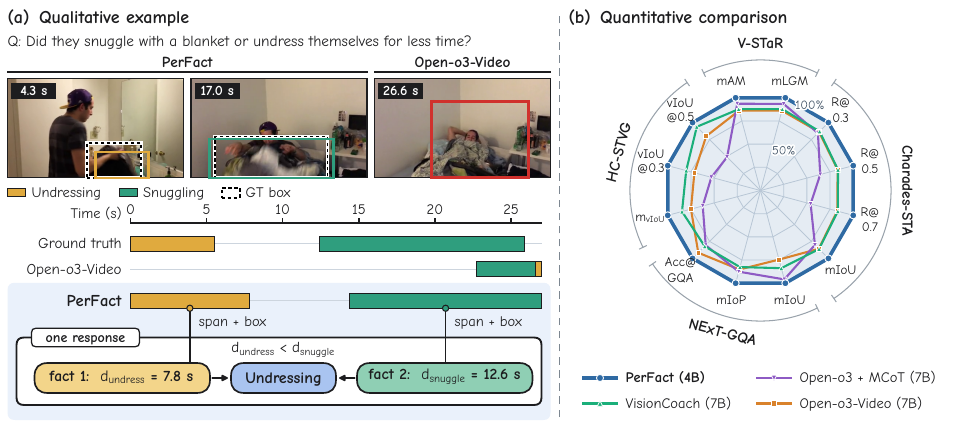}
\caption{\textbf{Fact grounding and cross-benchmark evaluation.} (a) In a single response, PerFact decomposes the question and grounds each action with a temporal span and spatial evidence. It then compares the durations and identifies undressing as the shorter action. (b) The radar chart compares PerFact (4B) with Open-o3 + MCoT (7B), Open-o3-Video (7B), and VisionCoach (7B) on V-STaR, Charades-STA, NExT-GQA, and HC-STVG datasets.}
    \label{fig:teaser}
 \end{center}
 }]

\input{main}
 
{\small
\bibliographystyle{ieee_fullname}
\bibliography{content}
}

\newpage

\maketitlesupplementary

\renewcommand{\thesection}{\Alph{section}}
\renewcommand{\thefigure}{\Alph{section}.\arabic{figure}}
\renewcommand{\thetable}{\Alph{section}.\arabic{table}}
\renewcommand{\theequation}{\Alph{section}.\arabic{equation}}
\renewcommand{\thealgorithm}{\Alph{section}.\arabic{algorithm}}

\setcounter{page}{1}
\setcounter{section}{0}

\input{supp}

\end{document}

%% file: preamble.tex
\usepackage{booktabs}
\usepackage{multirow}
\usepackage{xcolor}
\usepackage{makecell}
\usepackage[most]{tcolorbox} 
\definecolor{pbBlue}{HTML}{3B6EA8}   \definecolor{pbBlueBg}{HTML}{9DB8E8}
\definecolor{pbGold}{HTML}{9A6B00}   \definecolor{pbGoldBg}{HTML}{F2C46B}
\definecolor{pbGreen}{HTML}{2E8B6A}  \definecolor{pbGreenBg}{HTML}{8FD6B8}
\definecolor{pbPurple}{HTML}{6B4C9A} \definecolor{pbPurpleBg}{HTML}{CBB8EC}

\newtcolorbox{pbox}[3]{%
  enhanced, colback=white, colframe=black!70, boxrule=0.5pt, arc=2pt,
  left=5pt, right=5pt, top=7pt, bottom=4pt,
  before skip=13pt, after skip=0pt,
  segmentation style={dashed, black!35, line width=0.4pt},
  attach boxed title to top left={xshift=7pt, yshift=-6pt},
  boxed title style={colback=#2, colframe=black!70, boxrule=0.5pt, arc=2pt, left=4pt, right=4pt, top=0.5pt, bottom=0.5pt},
  title=#3, coltitle=black, fonttitle=\small\bfseries,
  before upper={\def\pcolor{#1}\small\raggedright\setlength{\parindent}{0pt}}}

%% file: main.tex
\begin{abstract}
Grounded compositional video question answering (videoQA) requires combining several visual facts and localizing the evidence for each. However, answer-only rewards ignore evidence, pooled localization scores can hide missed facts, and grounding sub-questions separately requires multiple model calls. To this end, we formulate grounded compositional videoQA to require a final answer and, for each perceptual sub-question, an intermediate answer with localized evidence. Specifically, we construct AGQA-Ground by linking perceptual sub-questions to action spans and timestamped object boxes. Additionally, we propose PerFact, which generates a question decomposition, grounded intermediate answers, and the final answer in a single structured response. Furthermore, PerFact assigns credit directly to evidence tokens by comparing localization scores across sampled responses for each matched sub-question and annotated evidence type during reinforcement learning. Empirically, PerFact achieves competitive performance with state-of-the-art methods on AGQA-1000, Charades-STA, NExT-GQA, and HC-STVG.
\end{abstract}


\section{Introduction}\label{sec:intro}


Compositional video questions require models to combine facts about actions and objects across a video~\cite{grunde2021agqa,gandhi2022measuring}. A duration comparison, for example, depends on the start and end of each action. Additionally, models for grounded video question answering (VideoQA) report evidence such as temporal intervals and timestamped bounding boxes alongside their answers~\cite{meng2025open,lee2026visioncoach}. As a result, these predictions let readers check each cited observation against the video.


However, \emph{answer-only rewards give equal credit to correct responses with different evidence}. In Fig.~\ref{fig:teaser}a, a grounded baseline answers a duration comparison correctly and places the start of an action at the end of the video. Moreover, \emph{pooled grounding scores can obscure a missed fact when another is well localized}. Our training-free Decompose-Ground-Reason (DGR) workflow improves performance across benchmarks (Fig.~\ref{fig:teaser}b) and \emph{requires a separate model call to ground each sub-question}. These observations motivate \emph{direct grounding feedback for each fact during training} and \emph{a single response for the entire question}.

In this paper, we propose \textbf{\textit{Per}}ceptual \textbf{\textit{Fact}}s, PerFact, which generates a question decomposition, intermediate answers in dependency order, localized evidence for perceptual facts, and the final answer in \emph{a single structured response}. We train the model on annotated reasoning traces and then refine it with group relative policy optimization (GRPO)~\cite{shao2024deepseekmath}. Each evidence slot pairs a reference sub-question with an annotated evidence type. During GRPO, we standardize localization scores within each slot across responses with a matching sub-question and \emph{assign the resulting advantages directly to the corresponding evidence tokens}.

\noindent\textbf{Contributions.} First, we formulate grounded compositional VideoQA as a task that requires a final answer and, for each perceptual sub-question, an intermediate answer with localized evidence. We construct AGQA-Ground to support this task with annotated training traces and the video-disjoint AGQA-1000 split. Second, we introduce PerFact, which generates a question decomposition, grounded intermediate answers, and the final answer in a structured response. During reinforcement learning, we compare localization scores across sampled responses for each matched sub-question and annotated evidence type and assign credit directly to the corresponding evidence tokens. Third, PerFact achieves competitive performance with state-of-the-art methods on AGQA-1000, Charades-STA, NExT-GQA, and HC-STVG.

\section{Related Work}\label{sec:related_work}

\noindent\textbf{Grounded Video Question Answering.}
Grounded VideoQA evaluates answer correctness and the localization of supporting evidence. Specifically, visual question answering benchmarks link answers to spatial annotations~\cite{lee2026multihopspatial}. Meanwhile, TVQA+~\cite{lei2020tvqa+} provides spatio-temporal annotations, and TimeChat~\cite{ren2024timechat} studies temporal grounding in long videos. Additionally, NExT-GQA~\cite{xiao2024can} shows that models can answer correctly despite weak temporal grounding. For multi-step questions, MultiHop-EgoQA~\cite{chen2025grounded} and CaST-Bench~\cite{zhang2026cast} assess supporting evidence. VideoZeroBench~\cite{meng2026videozerobench} applies stricter evidence checks, while OmniGround~\cite{gao2026omniground} evaluates grounding in complex scenes.

\noindent\textbf{Question Decomposition for Video Reasoning.}
Modular networks and visual programs make intermediate reasoning explicit~\cite{mascharka2018transparency,suris2023vipergpt}. AGQA~\cite{grunde2021agqa} and ANetQA~\cite{yu2023anetqa} are compositional VideoQA, while AGQA-Decomp~\cite{gandhi2022measuring} represents questions as directed acyclic graphs of sub-questions. At inference, STAIR~\cite{wang2024stair} and MoReVQA~\cite{min2024morevqa} use staged pipelines, whereas LTR~\cite{liao2025divide} recursively decomposes questions into perceptual sub-questions. Align and Aggregate~\cite{liao2024align} uses question graphs to align clips and combine subanswers. Video-of-Thought~\cite{fei2024video} analyzes actions and verifies answers with grounded object tracklets. In Sec.~\ref{sec:diagnosis}, we use sub-question graphs to vary queries while keeping perceptual facts fixed.

\noindent\textbf{Perceptual Bottlenecks.}
Studies of visual reasoning document reliance on language priors and errors in basic perception~\cite{tong2024eyes,lin2026perceptionbench}. Specifically, PAPO~\cite{wang2026perception} identifies perceptual errors as a major source of multimodal reasoning failures, and VCR-Bench~\cite{qi2025vcr} reports that most evaluated video models score lower on perceptual steps than on reasoning steps. Analyses of multimodal chain-of-thought also report diminishing visual reflection and reduced performance on some spatial tasks~\cite{jin2026look,kancheti2026chain}. In this work, we quantify how edits to perceptual answers affect downstream reasoning (Sec.~\ref{sec:diagnosis}).

\noindent\textbf{Credit Assignment for Grounded Video Reasoning.}
Video-R1~\cite{feng2026video} rewards answer correctness, while Time-R1~\cite{wang2026time} scores predicted temporal spans against reference intervals. Open-o3-Video~\cite{meng2025open} aggregates answer and spatiotemporal evidence rewards at the response level, which can obscure individual localization errors. In GRPO~\cite{shao2024deepseekmath}, tokens in a response share an advantage. For finer-grained credit assignment, VideoP2R~\cite{jiang2026videop2r} assigns separate advantages to perception and reasoning, using a text-only judge to assess whether the perceptual description supports the answer. At the token level, PGPO~\cite{ye2026not} and PRPO~\cite{li2026prpo} adjust advantages based on visual dependence, and AT-RL~\cite{jiao2026credit} selects tokens using cross-modal attention connectivity.

\begin{figure}[!t]
    \centering
    \includegraphics[width=.85\linewidth]{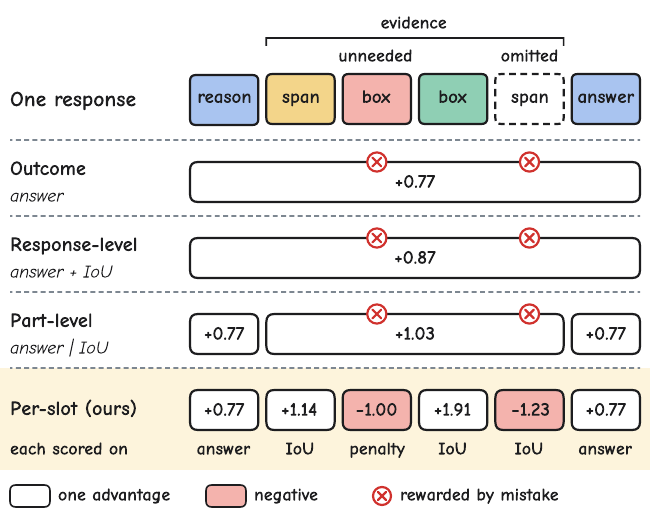}
    \caption{\textbf{Credit assignment on one grounded response.} The comparison shows outcome credit~\cite{feng2026video}, response-level grounding credit~\cite{meng2025open}, part-level credit~\cite{jiang2026videop2r}, and per-slot credit for a response with an omitted span and a box that receives a fixed penalty. The symbol $\otimes$ marks incorrect credit.}
    \label{fig:compare_other}
    \vspace{-7mm}
\end{figure}

Our proposed approach assigns credit to evidence slots, each defined by an annotated node and a modality. It scores each slot against its reference and standardizes the resulting scores across responses containing a sub-question matched to the same node (Eq.~\eqref{eq:slotadv}). At matched nodes, omitted annotated modalities receive a score of zero. A fixed negative advantage applies to near-duplicate evidence and evidence for unannotated modalities as illustrated in Fig.~\ref{fig:compare_other}.

\begin{figure*}[t]
    \centering
    \includegraphics[width=\linewidth]{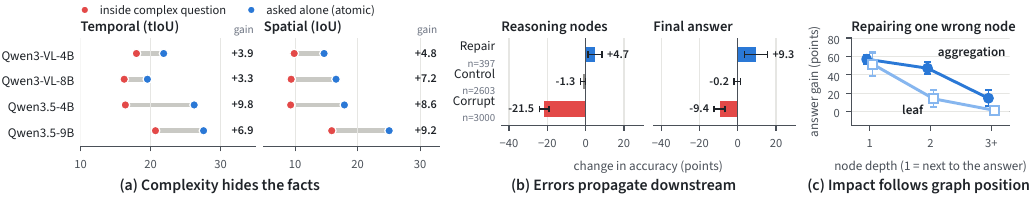}
    \caption{\textbf{Query-format and intermediate-answer diagnostics.} (a) Gain in per-fact localization from querying each fact separately, relative to the complex question. We compare four zero-shot backbones on 679 span nodes and 2,662 box nodes, with 95\% confidence intervals. (b) Change in downstream reasoning and final-answer accuracy after editing perceptual answers in the fine-tuned Qwen3-VL-4B diagnostic. The counts $n$ refer to question-seed pairs. Repair applies to pairs with an incorrect perceptual answer, and control applies to the remaining pairs. (c) Change in final-answer accuracy after repairing one node, grouped by depth and by whether the node is a leaf. The three depth groups contain 1,275, 661, and 452 repairs, respectively, with $3{+}$ denoting depth $\geq 3$.}
    \label{fig:chain}
    \vspace{-6mm}
\end{figure*}

\section{Localization and Answer Diagnostics}
\label{sec:diagnosis}
\label{sec:diagnosis}

Prior work link multimodal reasoning errors to visual perception failures~\cite{qi2025vcr,wang2026perception}. AGQA-Decomp question graphs~\cite{gandhi2022measuring} are used to compare localization of the same reference facts across query formats. We intervene on intermediate answers to examine error propagation to final answers (Fig.~\ref{fig:chain}). Both  query-format and intermediate-answer studies use 1{,}500 questions (6{,}910 sub-question nodes) from 971 videos, disjoint from AGQA-1000. Training-free Decompose-Ground-Reason (DGR) evaluation uses AGQA-1000. A node is classified as \emph{perceptual} (P) if its answer is directly grounded in the scene graph, and as \emph{reasoning} (R) otherwise.

\subsection{Fact Localization Across Query Formats}
We compare evidence recovery on four zero-shot backbones with fixed frames and annotated nodes. We test the complex question and answer options with and without reference sub-questions, plus one reference sub-question per call. We score with timestamp-aware IoU~\cite{wang2026time} and time-discounted IoU. Sec.~\ref{app:atomic} details the prompts and comparisons.

\noindent\textbf{\findingone{\textit{Finding~1.}} \textit{Complex questions impair evidence localization.}} Across four backbones, separate reference sub-question queries improve temporal and spatial scores by 3.3--9.8 and 4.8--9.2 points, respectively, over the complex questions alone. All 95\% confidence intervals lie above zero (Fig.~\ref{fig:chain}a), with gains persisting on nodes where both formats predict evidence. Adding reference subquestions to the original prompt in a single call improves temporal scores by 4.6--11.3 points, while separate queries yield an additional 2.5--6.6 spatial points (supplementary Table~\ref{tab:atomic}). The temporal gain motivates listing subquestions in PerFact's response, while the spatial gap motivates direct localization supervision for matched perceptual subquestions (Sec.~\ref{sec:learned}).

\subsection{Downstream Effects of Intermediate Answers}
Qwen3-VL-4B predicts node answers in reference-graph order. For each question and fine-tuning seed, we replace selected intermediate answers, regenerate downstream steps, and compare with the unedited run. We bootstrap videos to estimate confidence intervals (supplementary Sec.~\ref{app:protocol}).

\noindent\textbf{\findingtwo{\textit{Finding~2.}} \textit{Editing perceptual answers changes downstream accuracy in the diagnostic model.}} Each intervention replaces all perceptual answers: corruption uses incorrect answers, while repair and control use reference answers for question--seed pairs with and without perceptual errors, respectively. Corruption reduces reasoning accuracy from 72.2\% to 50.7\% and final-answer accuracy by 9.4 points. Among pairs with perceptual errors (397 of 3{,}000), repair improves reasoning and final-answer accuracy by 4.7 and 9.3 points, respectively, while control changes final-answer accuracy by only $-0.2$ points (Table~\ref{tab:intervention}). Across all pairs, the pooled oracle gain is $+1.0$ point (95\% CI $[-0.6, 2.8]$, Table~\ref{tab:oracle}). Separately, gold grounding raises final-answer accuracy from 62.0\% to 64.9\% (gain: 2.9 points, 95\% CI $[1.6, 4.1]$, supplementary Table~\ref{tab:oracle}). Node-type stratification also associates correct perceptual inputs with higher downstream reasoning accuracy (supplementary Sec.~\ref{app:correlational}).

We then measure how editing one intermediate answer at other depths
in the reference graph affects answer accuracy.

\noindent\textbf{\findingtri{\textit{Finding~3.}} \textit{Single-node repair gains decline with depth.}} Depth measures distance from the final-answer node, with immediate predecessors at depth~1. With node types pooled, repair gains are 56.5, 34.0, and 7.5 points at depths~1, 2, and $\geq 3$, respectively. Corruption drops are 35.0, 14.0, and 10.0 points, while control changes stay within one point (Fig.~\ref{fig:chain}c and Table~\ref{tab:position}). Replacing all node answers at a given depth likewise yields smaller effects at greater depths (Table~\ref{tab:depthset}). Since most perceptual nodes are leaves, we adjust for graph position in the corruption regression. The adjusted difference for reasoning versus perceptual nodes is $-1.7$ points (95\% CI $[-4.8, 1.0]$, supplementary Sec.~\ref{app:position}).


\begin{table}[t]
\centering
\footnotesize
\setlength{\tabcolsep}{3.5pt}
\caption{\textbf{Downstream accuracy (\%) under group interventions.} Cells show reasoning-node or final-answer accuracy before and after replacing all perceptual answers per question. Paired changes (percentage points) and their 95\% confidence intervals from bootstrapping videos appear below. $n$ counts question--seed pairs across two fine-tuning seeds.}
\label{tab:intervention}
\begin{tabular}{lccc}
\toprule
Intervention & n &Downstream R & Final \\
\midrule
\makecell[l]{Repair\\[-2pt]\textcolor{gray}{\scriptsize Wrong $\to$ Gold}}
&
397
&
\makecell{$70.5 \to 75.3$\\[-2pt]
\textbf{+4.7} {\scriptsize\textcolor{gray}{[1.1, 8.5]}}}
&
\makecell{$54.7 \to 64.0$\\[-2pt]
\textbf{+9.3} {\scriptsize\textcolor{gray}{[3.4, 15.5]}}}
\\
\midrule
\makecell[l]{Control\\[-2pt]\textcolor{gray}{\scriptsize Correct $\to$ Gold}}
&
2,603
&
\makecell{$72.6 \to 71.3$\\[-2pt]
$-1.3$ {\scriptsize\textcolor{gray}{[$-2.7$, 0.1]}}}
&
\makecell{$63.2 \to 62.9$\\[-2pt]
$-0.2$ {\scriptsize\textcolor{gray}{[$-1.8$, 1.3]}}}
\\
\midrule
\makecell[l]{Corrupt\\[-2pt]\textcolor{gray}{\scriptsize Any $\to$ Wrong}}
&
3,000
&
\makecell{$72.2 \to 50.7$\\[-2pt]
\textbf{$-21.5$} {\scriptsize\textcolor{gray}{[$-24.2$, $-19.0$]}}}
&
\makecell{$62.0 \to 52.6$\\[-2pt]
\textbf{$-9.4$} {\scriptsize\textcolor{gray}{[$-12.3$, $-6.7$]}}}
\\
\bottomrule
\end{tabular}
\vspace{-6mm}
\end{table}

\section{Problem Formulation}\label{sec:prob_form}

Let $\mathcal W(V)$ denote the set of visual facts observable in video $V$. For a question $q$, the perceptual sub-questions target a subset $\mathcal W_q\subseteq\mathcal W(V)$. In addition to answering $q$, the task requires an estimate of this subset, as defined in Eq.~\eqref{eq:prob}.
\begin{equation}
    \label{eq:prob}
    (V,q)\longmapsto
    \bigl(\underbrace{\{\hat f_k\}_{k=1}^{K}}_{\hat{\mathcal W}_q},
    \hat a\bigr),
\end{equation}
where $\hat a$ is the answer to $q$ and $\hat{\mathcal W}_q$ estimates $\mathcal W_q$ from $K$ perceptual sub-questions. Each fact prediction $\hat f_k=(q_k,\hat a_k,\hat z_k)$ records a sub-question $q_k$, its predicted answer $\hat a_k$, and its evidence $\hat z_k=(\hat\tau_k,\hat B_k)$. The evidence comprises a time interval $\hat\tau_k$ and a possibly empty set $\hat B_k$ of timestamped boxes $(b,\phi)$. To supervise these predictions, we introduce AGQA-Ground, a dataset of decomposed video questions with spatio-temporal evidence derived from scene graphs (Sec.~\ref{sec:data}). In the reference decomposition graph $\mathcal G_q^\star$, $z_i^\star=(\tau_i^\star,B_i^\star)$ denotes the evidence for perceptual node $i$.

At inference, DGR grounds each sub-question independently and passes $\hat{\mathcal W}_q$ to a separate reasoner (Sec.~\ref{sec:dgr}). By contrast, PerFact generates $\hat{\mathcal W}_q$ and $\hat a$ in a single structured response conditioned on $(V,q)$ (Sec.~\ref{sec:learned}). Moreover, during training, PerFact matches sub-question $q_k$ to reference node $i$ and scores its evidence in a separate slot $(i,m)$ for each annotated modality $m\in\{\tau,B\}$. The resulting token-level advantages can differ even among responses whose final answers receive the same correctness label.


\section{The Proposed Approach} \label{sec:method}
In this section, we construct AGQA-Ground by linking perceptual sub-questions to visual evidence (Sec.~\ref{sec:data}). We then train PerFact to generate a structured response, using the annotated traces for supervised fine-tuning and the reference evidence for per-slot scoring during GRPO (Sec.~\ref{sec:learned}).
\begin{figure}[!t]
    \centering
    \includegraphics[width=.8\linewidth]{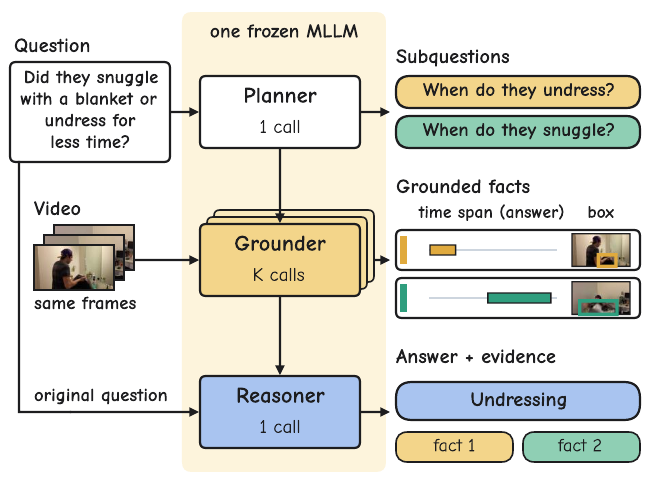}
    \caption{\textbf{Our proposed Decompose-Ground-Reason (DGR) pipeline.} The planner first decomposes the input question into $K$ perceptual sub-questions. Using a shared set of video frames, the grounder returns an answer, a temporal span, and bounding boxes for each sub-question. The reasoner then uses these grounded facts to answer the original question. A single frozen multimodal LLM performs all three roles in $K{+}2$ calls.}
    \label{fig:TF}
    \vspace{-7mm}
\end{figure}

\subsection{AGQA-Ground}
\label{sec:data}
We construct AGQA-Ground from the AGQA training split~\cite{grunde2021agqa} by linking facts in AGQA-Decomp question graphs~\cite{gandhi2022measuring} to evidence in Action Genome scene graphs~\cite{ji2020action}. Specifically, we ground action nodes with annotated episode spans and object nodes with timestamped bounding boxes. These annotations provide 1,443 temporal and 5,131 spatial evidence slots across 3,000 GRPO prompts (2.19 per prompt). Additionally, we use multiple-choice questions for automatic answer verification. Each training trace lists annotated sub-questions and their answers in dependency order. Moreover, it includes available evidence for perceptual nodes and a derivation of the final answer. In particular, Qwen3.5-9B~\cite{qwen3.5} then generates reasoning sentences from the video frames and annotated trace. For evaluation, we hold out 1,000 questions from distinct videos to form the AGQA-1000 dataset. Supplementary Sec.~\ref{app:data} details annotation coverage, splits, question formatting, and trace checks.

\subsection{The Decompose-Ground-Reason Workflow}
\label{sec:dgr}

\findingone{\textbf{\textit{Finding~1}}} shows that frozen models localize evidence more accurately when we query them separately for each reference sub-question. We use a frozen DGR pipeline to test whether this advantage extends to end-to-end video question answering with model-generated sub-questions (Fig.~\ref{fig:TF}). Given a video-question pair $(V,q)$, the planner generates perceptual sub-questions, and the grounder answers each independently using the same set of frames. The reasoner then combines the resulting facts to produce the final answer as in Eq.~\eqref{eq:tf_main}.
\begin{equation}
    \label{eq:tf_main}
    \begin{aligned}
        \{q_k\}_{k=1}^{K} &= \mathrm{Plan}(V,q),\\
        (\hat a_k,\hat z_k) &= \mathrm{Ground}(V,q_k),\\
        \hat{\mathcal W}_q &= \{\hat f_k\}_{k=1}^{K},
        \qquad \hat f_k=(q_k,\hat a_k,\hat z_k),\\
        \hat a &= \mathrm{Reason}(q,\hat{\mathcal W}_q),
    \end{aligned}
\end{equation}
where $K$ is the number of proposed sub-questions, $\hat a_k$ is the predicted answer to $q_k$, and $\hat z_k=(\hat\tau_k,\hat B_k)$ specifies the corresponding temporal interval and optional timestamped boxes. A single frozen model handles all $K+2$ calls, with one for planning, $K$ for grounding, and one for reasoning. On held-out questions, we evaluate predictions against reference annotations and find that the diagnostic improves spatial F1 across all four tested backbones (Table~\ref{tab:main_results}). 

\subsection{PerFact}
\label{sec:learned}
\begin{figure*}[t]
    \centering
    \includegraphics[width=.8\linewidth]{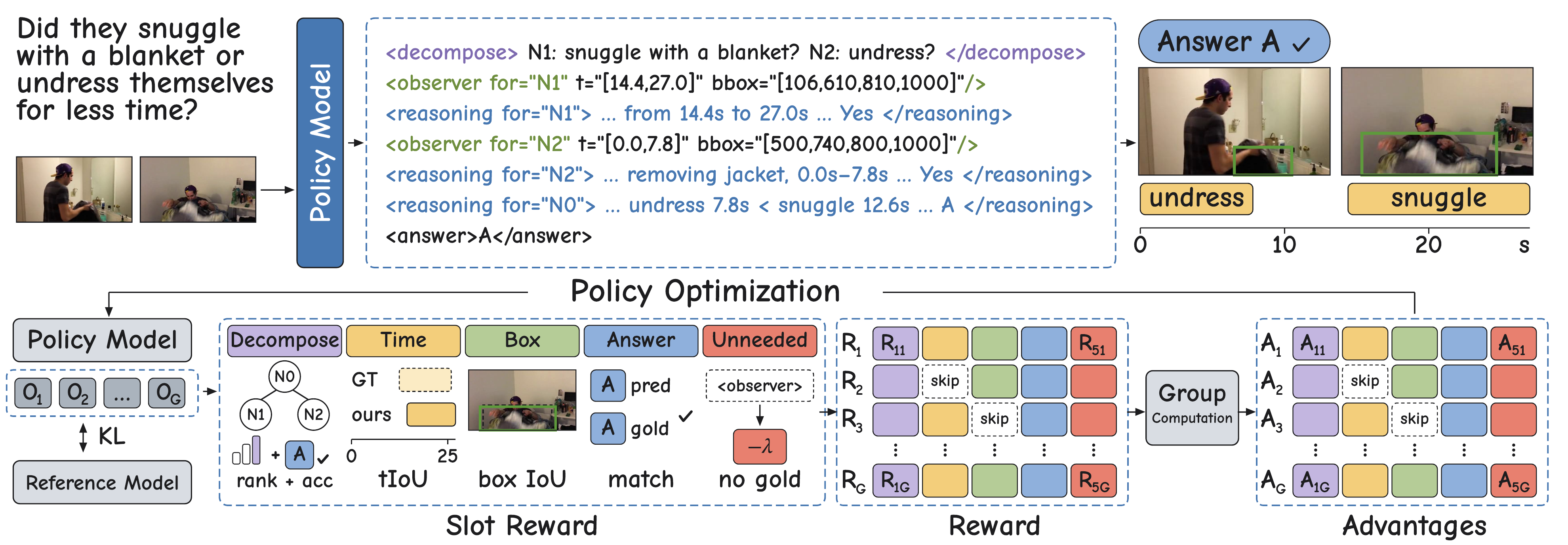}
    \caption{\textbf{PerFact training.} Supervised fine-tuning (SFT) sets the response structure. Group Relative Policy Optimization (GRPO) then assigns token-level decomposition, evidence, and accuracy advantages. Rows show sampled responses and columns show evidence slots. Slot scores are standardized across responses with a matching sub-question, using zero for omitted annotated modalities. Scored evidence tokens receive their slot advantages. At matched nodes, near-duplicates and evidence for unannotated modalities receive a fixed negative advantage. In the comparison, $\otimes$ marks incorrectly credited evidence.}
    \label{fig:method}
    \vspace{-6mm}
\end{figure*}

Given a video-question pair $(V,q)$, a single autoregressive policy $\pi_\theta$ forms $\hat{\mathcal W}_q$ by generating subquestions, answering them in dependency order, and attaching evidence to perceptual answers. It outputs the final answer $\hat a$ in the same response. During training, we use AGQA-Ground to supervise response structure and evidence localization (Fig.~\ref{fig:method}).

\subsubsection{Supervised Fine-Tuning}
\label{sec:PerFact_sft}
We supervise all three DGR roles with 4,829 AGQA-Ground traces. Annotated subquestions provide direct targets for the planner, and intermediate answers and evidence supervise grounding and reasoning. Additionally, we include external data to broaden coverage beyond Charades videos and the AGQA question grammar. We exclude external samples whose videos come from Charades or appear in our evaluation benchmarks (supplementary Sec.~\ref{app:decontamination}). After filtering, we retain 6,794 open-ended questions with spatiotemporal evidence from STGR-SFT~\cite{meng2025open} and 15,757 multiple-choice reasoning traces from Video-R1-CoT~\cite{feng2026video}. Moreover, we use source-specific system prompts to preserve each dataset's output format. We then minimize the negative log-likelihood of the target responses as formally defined in Eq.~\eqref{eq:sft}.
\begin{equation}
    \label{eq:sft}
    \mathcal L_{\mathrm{SFT}}(\theta)
    = -\mathbb E_{(V,q,y^\star)}
    \sum_{t=1}^{|y^\star|}
    \log \pi_\theta(y_t^\star \mid V,q,y_{<t}^\star),
\end{equation}
where the expectation is over training examples $(V,q,y^\star)$ with target response $y^\star$, and $y_t^\star$ and $y_{<t}^\star$ denote the token at position $t$ and the prefix before that token, respectively. 

\subsubsection{Reinforcement Learning with Evidence Credit}
\label{sec:PerFact_grpo}
We refine the supervised policy using group relative policy optimization (GRPO)~\cite{shao2024deepseekmath}. The evidence and accuracy advantages assign credit to the grounder and reasoner, respectively, while the planner receives indirect credit through the evidence and final answer elicited by its sub-questions. For each of 3,000 AGQA-Ground training prompts, we sample $G=8$ responses $\{y_j\}_{j=1}^{G}$ from the rollout policy.

\noindent\textbf{Grounder Credit.} Pooling evidence scores can mask missing evidence in a correct duration comparison with only one accurately localized action. Moreover, single-node repair gains in final-answer accuracy fall from 56.5 points at depth~1 to 7.5 at depths $\geq 3$ (\findingtri{\textbf{\textit{Finding~3}}}, Fig.~\ref{fig:chain}c). We therefore assign advantages to the corresponding evidence tokens by comparing evidence across responses within each slot $(i,m)$, where modality $m\in\{\tau,B\}$ is annotated at reference node $i$ (Fig.~\ref{fig:compare_other}). We greedily match generated subquestions to reference nodes one-to-one by lexical overlap (supplementary Sec.~\ref{app:reward}). Evidence for unmatched subquestions, including paraphrases with little overlap, receives the accuracy advantage. Additionally, across 24,000 rescored rollouts, alternative lexical or S-BERT matchers change at most 0.42\% of advantage signs (Pearson $r\geq 0.97$ relative to the training matcher, supplementary Table~\ref{tab:matcher}). Let $\mathcal Y_i$ index responses with a subquestion matched to $i$. For $j\in\mathcal Y_i$, we score the first evidence entry for $i$, $\hat z_{j,i}=(\hat\tau_{j,i},\hat B_{j,i})$, setting $v_{j,i}^{m}=0$ if its value for $m$ is missing or unparseable.


For a stated span, PerFact takes the maximum timestamp-aware IoU~\cite{wang2026time} over reference intervals, as in Eq.~\eqref{eq:qt}.
\begin{equation}
    \label{eq:qt}
    v_{j,i}^{\tau}
    = \max_{\tau'\in\tau_i^\star}
        \mathrm{tIoU}(\hat\tau_{j,i},\tau'),
\end{equation}
where $\mathrm{tIoU}$ discounts interval IoU according to the start and end boundary errors normalized by the video duration.

For a stated box, we adapt the Open-o3-Video scoring rule~\cite{meng2025open} by discounting box IoU according to the difference between predicted and reference timestamps, as in Eq.~\eqref{eq:qs}.
\begin{equation}
    \label{eq:qs}
    \begin{split}
    v_{j,i}^{B}=\max_{(b',\phi')\in B_i^\star}\biggl[
        &\mathrm{IoU}(\hat b_{j,i},b')\\
        &{}\cdot\exp\!\left(
        -\frac{(\hat\phi_{j,i}-\phi')^2}{2h^2}\right)
    \biggr],
    \end{split}
\end{equation}
where $(\hat b_{j,i},\hat\phi_{j,i})\in\hat B_{j,i}$ is the scored bounding box and timestamp, and $h>0$ is the temporal tolerance.

We then standardize each slot's scores across $\mathcal Y_i$, including zero scores for missing or unparseable evidence at matched nodes. Accordingly, only responses with a matched subquestion qualify for direct slot credit, as in Eq.~\eqref{eq:slotadv}.
\begin{equation}
    \label{eq:slotadv}
    A_{j,i}^{m}
    =
    \begin{cases}
    (v_{j,i}^{m}-\mu_i^{m})/\sigma_i^{m}, & \sigma_i^{m}>0,\\
    0, & \sigma_i^{m}=0,
    \end{cases}
    \qquad j\in\mathcal Y_i,
\end{equation}
where $\mu_i^m$ and $\sigma_i^m$ are the mean and standard deviation of $\{v_{j',i}^{m}\}_{j'\in\mathcal Y_i}$. At matched nodes, we assign a fixed advantage $-\lambda_s$, with $\lambda_s=1$, to evidence for an unannotated modality or evidence that nearly duplicates an earlier observation.
\begin{table}[t]
\centering
\caption{\textbf{AGQA-1000 answer accuracy and question-level evidence
localization (\%).} P, R, and F1 denote precision, recall, and F1 score, respectively. We mark the
\textbf{best} and \underline{second-best} reported scores per metric.}
\label{tab:main_results}
\setlength{\tabcolsep}{2pt}
\resizebox{.9\columnwidth}{!}{%
\begin{tabular}{@{}l c c rrr rrr@{}}
\toprule
\multirow{2}{*}{\textbf{Model / setting}} &
\multirow{2}{*}{\textbf{Params.}} &
\multirow{2}{*}{\textbf{Acc.}} &
\multicolumn{3}{c}{\textbf{Temporal}} &
\multicolumn{3}{c}{\textbf{Spatial}} \\
\cmidrule(lr){4-6}\cmidrule(l){7-9}
& & & \textbf{P} & \textbf{R} & \textbf{F1}
  & \textbf{P} & \textbf{R} & \textbf{F1} \\
\midrule
\multicolumn{9}{l}{\cellcolor{gray!15}\textbf{Base MLLMs (direct inference)}} \\[2pt]
Qwen3-VL~\cite{bai2025qwen3}
& 4B & 57.30 & 18.54 & 21.50 & 19.91
& 9.01 & 8.70 & 8.85 \\
Qwen3-VL~\cite{bai2025qwen3}
& 8B & 60.40 & 18.94 & 23.24 & 20.87
& 9.51 & 9.86 & 9.68 \\
Qwen3.5~\cite{qwen3.5}
& 4B & 59.00 & 23.62 & 22.35 & 22.97
& 11.44 & 9.87 & 10.59 \\
Qwen3.5~\cite{qwen3.5}
& 9B & 61.90 & 18.91 & 22.48 & 20.54
& 12.40 & 14.20 & 13.24 \\
\midrule
\multicolumn{9}{l}{\cellcolor{gray!15}\textbf{VideoQA Methods}} \\[2pt]
Video-R1~\cite{feng2026video}
& 7B & 57.20 & \multicolumn{3}{c}{--} & \multicolumn{3}{c}{--} \\
Time-R1~\cite{wang2026time}
& 7B & 59.70 & 20.59 & 20.93 & 20.76
& 3.21 & 2.89 & 3.04 \\
Open-o3-Video~\cite{meng2025open}
& 7B & 60.30 & 18.75 & 21.12 & 19.87
& 6.97 & 7.41 & 7.18 \\
VisionCoach~\cite{lee2026visioncoach}
& 7B & 62.50 & 20.51 & 22.32 & 21.38
& 7.75 & 8.20 & 7.97 \\
\midrule
\multicolumn{9}{l}{\cellcolor{gray!15}\textbf{Ours}} \\[2pt]
\multicolumn{9}{l}{\textit{Training-free DGR}} \\[1pt]
Qwen3-VL
& 4B & 58.00 & 21.99 & 32.60 & 26.26
& 9.54 & 11.33 & 10.36 \\
Qwen3-VL
& 8B & 60.40 & 22.18 & 29.49 & 25.32
& 11.35 & 13.71 & 12.42 \\
Qwen3.5
& 4B & 59.20 & 21.75 & 28.42 & 24.64
& 12.72 & 15.10 & 13.81 \\
Qwen3.5
& 9B & 62.30 & 17.85 & 23.84 & 20.41
& 13.67 & 14.76 & 14.19 \\
\addlinespace[2pt]
\multicolumn{9}{l}{\textit{PerFact}} \\[1pt]
SFT
& 4B & \underline{64.90} & \underline{33.78}
& \underline{33.81} & \underline{33.79}
& \underline{25.90} & \underline{24.89} & \underline{25.39} \\
\rowcolor{cyan!12}
SFT + GRPO (full)
& 4B & \textbf{68.20} & \textbf{43.01} & \textbf{44.46}
& \textbf{43.72} & \textbf{30.40} & \textbf{30.52} & \textbf{30.46} \\
\bottomrule
\end{tabular}%
}
\vspace{-5mm}
\end{table}
\noindent\textbf{Reasoner Credit.} We assign the accuracy advantage to reasoning and final-answer tokens. The reward scores final-answer correctness. It awards a bounded word-count bonus for explanations accompanying correct answers as in Eq.~\eqref{eq:atask}.
\begin{equation}
    \label{eq:atask}
    \begin{aligned}
    r_j &=
    \begin{cases}
        0.7+0.3\ell_j, & c_j=1,\\
        -0.3\ell_j, & c_j=0,
    \end{cases}\\
    A_j^{\mathrm{acc}} &= (r_j-\bar r)/\sigma_r,
    \end{aligned}
\end{equation}
where $c_j\in\{0,1\}$ indicates a correct answer in a single terminal \texttt{<answer>} block. The $\ell_j$ averages $\min(n/24,1)$ over reasoning blocks of word count $n$ and is zero if none exist. Up to the 24-word cap, added words reward correct answers and penalize incorrect ones. Any unpaired \texttt{<reasoning>} tag sets $r_j=-0.3$. Group rewards have mean $\bar r$ and standard deviation $\sigma_r$, with $A_j^{\mathrm{acc}}=0$ if $\sigma_r=0$.

\noindent\textbf{Planner Credit.} Because the planner's sub-questions determine which facts the policy attempts to ground, we credit the decomposition based on the resulting evidence and final answer. To make localization scores comparable across modalities, we pool and rank evidence scores across the $G$ responses separately for each modality. An item's rank score equals the fraction of pooled scores below its evidence score plus half the fraction tied with it. We then combine these rank scores with final-answer correctness, as in Eq.~\eqref{eq:decomp}.
\begin{equation}
    \label{eq:decomp}
    \begin{aligned}
    r_j^{\mathrm{dec}}
        &= \operatorname{mean}_{m\in\mathcal M}u_j^m
            +\lambda_{\mathrm{dec}}c_j,\\
    A_j^{\mathrm{dec}}
        &= (r_j^{\mathrm{dec}}-\bar r^{\mathrm{dec}})
            /\sigma_{r^{\mathrm{dec}}},
    \end{aligned}
\end{equation}
where $u_j^m$ averages rank scores for modality $m$ in $y_j$ (zero if no items for $m$ are scored), allowing partial decompositions to earn planner credit. We fix $\lambda_{\mathrm{dec}}=0.5$ and let $\mathcal M$ denote the modalities with scored evidence in the group. If $\mathcal M=\emptyset$, the mean over modalities is zero, so the reward is $\lambda_{\mathrm{dec}}c_j$. The $G$ decomposition rewards have mean $\bar r^{\mathrm{dec}}$ and standard deviation $\sigma_{r^{\mathrm{dec}}}$, with $A_j^{\mathrm{dec}}=0$ when $\sigma_{r^{\mathrm{dec}}}=0$.

\begin{table}[t]
\centering
\caption{\textbf{Answer accuracy and grounding on V-STaR (\%).} Chain orders are $\text{what} \to \text{when} \to \text{where}$ (C1) and $\text{what} \to \text{where} \to \text{when}$ (C2). We mark the \textbf{best} and \underline{second-best} distinct model scores per metric column.}
\label{tab:vstar}
\setlength{\tabcolsep}{1.5pt}
\resizebox{.9\columnwidth}{!}{%
\begin{tabular}{@{}l c rrrrrrr@{}}
\toprule
\multirow{2}{*}{\textbf{Model}} &
\multirow{2}{*}{\textbf{Params.}} &
\multirow{2}{*}{\textbf{What}} &
\multicolumn{2}{c}{\textbf{When}} &
\multicolumn{2}{c}{\textbf{Where}} &
\multicolumn{2}{c}{\textbf{Overall}} \\
\cmidrule(lr){4-5}\cmidrule(lr){6-7}\cmidrule(l){8-9}
& & & \textbf{C1} & \textbf{C2} & \textbf{C1} & \textbf{C2}
  & \textbf{mAM} & \textbf{mLGM} \\
\midrule
GPT-4o~\cite{hurst2024gpt}
& -- & 60.8 & 16.7 & 12.8 & 6.5 & 3.0 & 26.8 & 38.2 \\
Gemini-2-Flash~\cite{comanici2025gemini}
& -- & 53.0 & 24.5 & 23.8 & 4.6 & 2.2 & 26.9 & 35.6 \\
\addlinespace[2pt]
Video-LLaMA3~\cite{zhang2025videollama}
& 7B & 41.9 & 23.0 & 23.1 & 0.9 & 0.2 & 21.7 & 27.0 \\
LLaVA-Video~\cite{zhang2024llava}
& 7B & 49.5 & 10.5 & 12.2 & 1.9 & 1.3 & 20.8 & 27.3 \\
VideoChat2~\cite{li2024mvbench}
& 7B & 36.2 & 13.7 & 12.5 & 2.5 & 1.0 & 17.0 & 20.3 \\
InternVL-2.5~\cite{chen2024expanding}
& 8B & 44.2 & 8.7 & 7.8 & 0.7 & 0.1 & 17.6 & 24.9 \\
Qwen2.5-VL~\cite{bai2025qwen25vl}
& 7B & 33.5 & 15.4 & 13.8 & 17.0 & 2.5 & 19.3 & 22.4 \\
VideoZoomer~\cite{ding2026videozoomer}
& 7B & 56.5 & 20.4 & 20.8 & 2.8 & 0.7 & 26.2 & 36.0 \\
VideoTemp-o3~\cite{liu2026videotemp}
& 7B & 37.0 & 16.8 & 24.1 & 1.3 & 0.4 & 19.4 & 23.4 \\
Video-o3~\cite{zeng2026video}
& 7B & 31.7 & 26.8 & 25.2 & 0.0 & 0.0 & 19.3 & 22.8 \\
\addlinespace[2pt]
TRACE~\cite{guo2024trace}
& -- & 17.6 & 19.1 & 17.1 & 0.0 & 0.0 & 12.0 & 13.3 \\
Sa2VA~\cite{yuan2026sa2va}
& 8B & 16.4 & 0.1 & 0.0 & 32.3 & \underline{37.5} & 17.1 & 20.3 \\
\addlinespace[2pt]
Open-o3-Video~\cite{meng2025open}
& 4B & 59.7 & 25.1 & 23.8 & 31.2 & 8.1 & 34.6 & 47.3 \\
Open-o3-Video~\cite{meng2025open}
& 7B & 61.0 & 24.5 & 24.0 & 25.4 & 6.0 & 33.7 & 46.6 \\
Open-o3-Video~\cite{meng2025open}
& 8B & 61.1 & 24.9 & 23.5 & 33.2 & 8.8 & 35.5 & 49.0 \\
VisionCoach~\cite{lee2026visioncoach}
& 7B & 61.1 & 25.7 & 25.4 & 27.2 & 5.3 & 34.3 & 47.5 \\
Motion-o~\cite{galoaa2026motion}
& 8B & \underline{63.6} & 27.0 & 26.7 & 31.2 & 18.4
& 36.1 & 50.1 \\
Open-o3 + MCoT~\cite{galoaa2026motion}
& 7B & \textbf{64.1} & \textbf{27.3} & \underline{26.8}
& \underline{33.6} & \textbf{38.1} & \underline{36.6} & \underline{50.5} \\
\midrule
\rowcolor{cyan!12}
\textbf{PerFact (Ours)}
& 4B & 62.2 & \underline{27.2} & \textbf{27.7} & \textbf{33.8} & 21.9
& \textbf{39.1} & \textbf{54.1} \\
\textcolor{gray}{\textit{$\Delta$ vs.\ Qwen3-VL}} & \textcolor{gray}{4B} & \textcolor{gray}{\textit{+9.9}} & \textcolor{gray}{\textit{+10.5}} & \textcolor{gray}{\textit{+8.7}} & \textcolor{gray}{\textit{+11.8}} & \textcolor{gray}{\textit{+13.6}} & \textcolor{gray}{\textit{+10.6}} & \textcolor{gray}{\textit{+17.2}} \\
\bottomrule
\end{tabular}%
}
\vspace{-3mm}
\end{table}

\begin{table}[t]
\centering
\caption{\textbf{Temporal grounding (\%) on the Charades-STA test set (3,720 queries).} Our SFT and GRPO data exclude Charades-STA queries and all 1,334 test videos. $^\dagger$ marks baselines we evaluated. The training-free TFVTG$^\ast$ baseline uses a BLIP-2 Q-Former and the GPT-4 Turbo API. We mark the \textbf{best} and \underline{second-best} distinct model scores per metric column.}
\label{tab:charades}
\resizebox{.9\columnwidth}{!}{%
\begin{tabular}{@{}l c rrrr@{}}
\toprule
\textbf{Model} & \textbf{Params.} & \textbf{R@0.3} & \textbf{R@0.5}
& \textbf{R@0.7} & \textbf{mIoU} \\
\midrule
VideoChat~\cite{li2025videochat}
& 7B & 9.0 & 3.3 & 1.3 & 6.5 \\
VideoLLaMA~\cite{zhang2023video}
& 7B & 10.4 & 3.8 & 0.9 & 7.1 \\
Video-ChatGPT~\cite{maaz2024video}
& 7B & 20.0 & 7.7 & 1.7 & 13.7 \\
Valley~\cite{luo2026valley}
& 7B & 28.4 & 1.8 & 0.3 & 21.4 \\
\addlinespace[2pt]
Momentor~\cite{qian2024momentor}
& 7B & 42.6 & 26.6 & 11.6 & 28.5 \\
TimeChat~\cite{ren2024timechat}
& 7B & -- & 32.2 & 13.4 & -- \\
HawkEye~\cite{wang2024hawkeye}
& 7B & 50.6 & 31.4 & 14.5 & 33.7 \\
VTG-LLM~\cite{guo2025vtg}
& 7B & 51.2 & 33.8 & 15.7 & 34.4 \\
VTimeLLM~\cite{huang2024vtimellm}
& 7B & 51.0 & 27.5 & 11.4 & 31.2 \\
TFVTG$^\ast$~\cite{zheng2024training}
& -- & 67.0 & \underline{50.0} & 24.3 & \underline{44.5} \\
VideoChat-T~\cite{zeng2025timesuite}
& 7B & \underline{69.9} & 48.7 & 24.0 & -- \\
\addlinespace[2pt]
Open-o3-Video~\cite{meng2025open}
& 7B & 62.6 & 45.6 & 24.5 & 42.5 \\
VisionCoach~\cite{lee2026visioncoach}
& 7B & 63.2 & 45.8 & \underline{24.7} & 42.7 \\
Open-o3 + MCoT$^\dagger$~\cite{galoaa2026motion}
& 7B & 61.4 & 35.3 & 16.0 & 39.7 \\
\midrule
\rowcolor{cyan!12}
\textbf{PerFact (Ours)}
& 4B & \textbf{72.6} & \textbf{54.8} & \textbf{29.6} & \textbf{49.5} \\
\textcolor{gray}{\textit{$\Delta$ vs.\ Qwen3-VL}} & \textcolor{gray}{4B} & \textcolor{gray}{\textit{+13.7}} & \textcolor{gray}{\textit{+18.7}} & \textcolor{gray}{\textit{+13.4}} & \textcolor{gray}{\textit{+12.0}} \\
\bottomrule
\end{tabular}%
}
\vspace{-4mm}
\end{table}
\noindent\textbf{Token Advantages and Optimization.} We then assign each token the advantage associated with its evidence slot or response component as formally defined in Eq.~\eqref{eq:tokenadv}.
\begin{equation}
    \label{eq:tokenadv}
    \hat A_{j,t} =
    \begin{cases}
        A_{j,i}^{m}, & t\in\mathcal I_{j,i}^m,\\
        -\lambda_s, & t\in\mathcal P_j,\\
        A_j^{\mathrm{dec}}, & t\in D_j,\\
        A_j^{\mathrm{acc}}, & \text{otherwise},
    \end{cases}
\end{equation}
where $\mathcal I_{j,i}^m$, $\mathcal P_j$, and $D_j$ denote token positions in $y_j$ for slot $(i,m)$, evidence with the fixed penalty, and decomposition, respectively. At matched nodes, each slot receives its evidence tokens or, if the modality is omitted and a reasoning block exists, the block's opening tokens. Evidence tokens for unmatched subquestions receive the accuracy advantage.

Finally, we maximize the clipped GRPO objective using these token advantages, which is formally defined in Eq.~\eqref{eq:grpo}.
\begin{equation}
    \label{eq:grpo}
    \begin{aligned}
    \mathcal J(\theta)
        &= \mathbb E\!\left[
            \frac{1}{G}\sum_{j=1}^{G}\frac{1}{|y_j|}
            \sum_{t=1}^{|y_j|}
            \bigl(L_{j,t}^{\mathrm{clip}}-\beta\mathcal K_{j,t}\bigr)
        \right],\\
    L_{j,t}^{\mathrm{clip}}
        &= \min\!\left\{\rho_{j,t}\hat A_{j,t},
                         \bar\rho_{j,t}\hat A_{j,t}\right\}.
    \end{aligned}
\end{equation}
where the expectation is over prompts and sampled responses, and $|y_j|$ are the token count of response $y_j$. Given the context $(V,q,y_{j,<t})$, $\rho_{j,t}$ is the ratio of the probability of token $y_{j,t}$ under $\pi_\theta$ to that under the rollout policy $\pi_{\mathrm{old}}$. We compute the clipped ratio $\bar\rho_{j,t}=\mathrm{clip}(\rho_{j,t},1-\epsilon,1+\epsilon)$ with clipping parameter $\epsilon$. In the same context, $\mathcal K_{j,t}$ is the KL penalty for $\pi_\theta$ relative to $\pi_{\mathrm{ref}}$, and $\beta$ is its weight. At the start of each GRPO round, we set $\pi_{\mathrm{ref}}$ to the current policy.

\begin{table}[t]
\centering
\caption{\textbf{Grounded video question answering on NExT-GQA (\%).}
$^\dagger$ indicates baseline models we reproduce and evaluate. We mark the \textbf{best} and
\underline{second-best} distinct model scores per metric column.}
\label{tab:next_gqa}
\small
\resizebox{.9\columnwidth}{!}{%
\begin{tabular}{l c ccc}
\toprule
\textbf{Method} & \textbf{Params}. & \textbf{mIoU} & \textbf{mIoP} & \textbf{Acc@GQA} \\
\midrule
LangRepo~\cite{kahatapitiya2025language} & $8\times$7B & 18.5 & 31.3 & 17.1 \\
VideoStreaming~\cite{qian2024streaming} & 8.3B & 19.3 & 32.2 & 17.8 \\
Qwen3-VL$^\dagger$~\cite{bai2025qwen3} & 4B & 22.0 & 32.8 & 22.8 \\
LLoVi~\cite{zhang2024simple} & 1.8T & 20.0 & \underline{37.3} & 24.3 \\
HawkEye~\cite{wang2024hawkeye} & 7B & 25.7 & - & - \\
VideoChat-TPO~\cite{yan2025task} & 7B & 27.7 & 35.6 & \underline{25.5} \\
Open-o3-Video$^{\dagger}$~\cite{meng2025open} & 7B & 23.4 & 32.8 & 24.2 \\
VisionCoach$^{\dagger}$~\cite{lee2026visioncoach} & 7B & 26.3 & 31.8 & 21.7 \\
Open-o3 + MCoT$^{\dagger}$~\cite{galoaa2026motion} &  7B & \underline{30.1}	& 33.7	&21.3\\
\midrule
\rowcolor{cyan!12}
\textbf{PerFact (Ours)} & 4B
& \textbf{31.4} & \textbf{38.5} & \textbf{26.4} \\
\textcolor{gray}{\textit{$\Delta$ vs.Qwen3-VL}}
& 4B & \textcolor{gray}{\textit{+9.4}}
& \textcolor{gray}{\textit{+5.7}}
& \textcolor{gray}{\textit{+3.6}}\\
\bottomrule
\end{tabular}%
}
\vspace{-3mm}
\end{table}

\begin{table}[t]
\centering
\caption{\textbf{Zero-shot grounding performance on HC-STVG (\%).} $^\dagger$ indicates baseline models we reproduce and evaluate. We mark the \textbf{best} and \underline{second-best} distinct model scores per metric column.}
\label{tab:hcstvg}
\resizebox{.9\columnwidth}{!}{%
\begin{tabular}{lcccc}
\toprule
\textbf{Models} & \textbf{Params.} & \textbf{m\_vIoU} & \textbf{vIoU@0.3} & \textbf{vIoU@0.5} \\
\midrule
GPT-5.4 & - & \underline{20.2} & \underline{25.9} & 5.1 \\
VideoChat-R1.5~\cite{yan2026videochat} & 7B & 11.3 & 11.9 & 2.3 \\
VideoZoomer~\cite{ding2026videozoomer} & 7B & 7.2 & 5.35 & 0.6 \\
Video-o3~\cite{zeng2026video} & 7B & 3.8 & 3.6 & 0.3 \\
Open-o3-Video~\cite{meng2025open} & 7B & 17.1 & 22.6 & 5.2 \\

VisionCoach~\cite{lee2026visioncoach} & 7B & 19.3 & 25.4 & \underline{6.1} \\
Open-o3 + MCoT$^\dagger$~\cite{galoaa2026motion} & 7B & 14.2 & 16.8 & 3.2 \\
\midrule
\rowcolor{cyan!12}
\textbf{PerFact (Ours)} & 4B & \textbf{22.8} & \textbf{31.7} & \textbf{6.5} \\
\textcolor{gray}{\textit{$\Delta$ vs. Qwen3-VL}}
& \textcolor{gray}{4B} & \textcolor{gray}{\textit{+12.0}}
& \textcolor{gray}{\textit{+25.3}}
& \textcolor{gray}{\textit{+6.1}}\\
\bottomrule
\end{tabular}%
}
\vspace{-4mm}
\end{table}

\section{Experiment Results}
In this section, we report comparisons and transfer results, credit-assignment ablations, and a qualitative example.

\subsection{Experimental Setup}
\label{subsec:settings}

\noindent\textbf{Benchmarks and Metrics.}
We evaluate compositional video question answering on AGQA-1000, a video-disjoint AGQA-Ground split drawn from the original AGQA training set, and report multiple-choice accuracy separately from localization. For each question and modality, precision averages each prediction's best similarity to an annotated node, and recall averages each node's best similarity to a prediction. Pooling ignores subquestion assignments and permits prediction reuse across nodes. We average both scores over questions with reference evidence for that modality, then take their harmonic mean as F1 (supplementary Sec.~\ref{app:metrics}). On V-STaR~\cite{cheng2026v}, we report mean temporal IoU (\emph{When}) and mean visual IoU (\emph{Where}) per chain. Training-stage comparisons also report answer accuracy and the arithmetic mean across chains (mAM). Additionally, for in-domain sentence-to-moment retrieval on Charades-STA, we report mean IoU (mIoU) and recall at temporal IoU thresholds of 0.3, 0.5, and 0.7. We hold out all test videos and reserve the benchmark's queries for evaluation. On NExT-GQA~\cite{xiao2024can}, we assess temporal support for answers using mean IoP (mIoP), mIoU, and Acc@GQA, which requires a correct answer and $\mathrm{IoP}\geq 0.5$. Moreover, for sentence-to-tube grounding on out-of-domain movie clips from HC-STVG~\cite{tang2021human}, we report m\_vIoU and vIoU success rates at thresholds of 0.3 and 0.5.

\begin{table}[t]
\centering
\caption{\textbf{Credit assignment ablation on AGQA-1000 (\%).} We use the same reward computation across GRPO variants. \cmark{} indicates that the component's tokens receive their own advantage. \xmark{} indicates that they receive the accuracy advantage. The best results are in \textbf{bold}.}
\label{tab:credit_ablation}
\footnotesize
\begin{tabular}{cc|ccc}
\toprule
\textbf{Decomp.} &\textbf{ Evi.} & \textbf{MCQ} & \textbf{Temp. F1 }& \textbf{Spat. F1} \\
\midrule
\multicolumn{2}{c|}{\textit{SFT}} & 64.90 & 33.79 & 25.39 \\
\midrule
\cmark & \xmark   & \textbf{68.70} & 33.94 & 25.09 \\
\xmark   & \cmark & 66.60 & 39.18 & 28.60\\
\cmark & \cmark & 68.20 & \textbf{43.72} & \textbf{30.46} \\
\bottomrule
\end{tabular}%
\vspace{-3mm}
\end{table}

\begin{table}[!t]
\footnotesize
    \centering
    \caption{\textbf{Credit assignment granularity on AGQA-1000 (\%).} Variants use Qwen3-VL-4B with one seed, start from the same SFT checkpoint, and use the same reward computation. They differ only in how they assign advantages to tokens. Response-level assignment uses one advantage per response, computed from the sum of its rewards. Part-level assignment uses one advantage per part (decomposition, evidence, and answer) and computes the advantage from the mean slot score within the response. PerFact uses slot-level assignment. The best results are in \textbf{bold}.}
    \label{tab:level-credit}
    \begin{tabular}{l|ccc}
        \toprule
         \textbf{Credit Granularity} & \textbf{MCQ} & \textbf{Temp. F1} & \textbf{Spat.F1}\\
         \midrule
         Response-level credit & 65.90 & 42.30 & 27.07 \\
         Part-level credit &  66.60 & 42.16 & 29.33 \\
        Slot-level credit & \textbf{68.20} & \textbf{43.72} & \textbf{30.46} \\
         \bottomrule
    \end{tabular}%
\vspace{-5mm}
\end{table}
\noindent\textbf{Models and Training.} We adapt Qwen3-VL-4B~\cite{bai2025qwen3} with LoRA~\cite{hu2021lora} for PerFact and use the same backbone for ablations. We train for one SFT epoch on 27,380 samples, then run 750 GRPO steps on 3,000 AGQA-Ground prompts from 2,067 videos ($G{=}8$ responses per prompt). Experiments run on four NVIDIA RTX 5090 GPUs. Supplementary Table~\ref{tab:perfact_hparams} lists the SFT and GRPO hyperparameters. We evaluate zero-shot DGR with four frozen backbones (Qwen3-VL-4B, Qwen3-VL-8B~\cite{bai2025qwen3}, Qwen3.5-4B, and Qwen3.5-9B~\cite{qwen3.5}). Each acts as a planner, grounder, and reasoner within its run.

\begin{figure}
    \centering
    \includegraphics[width=\linewidth]{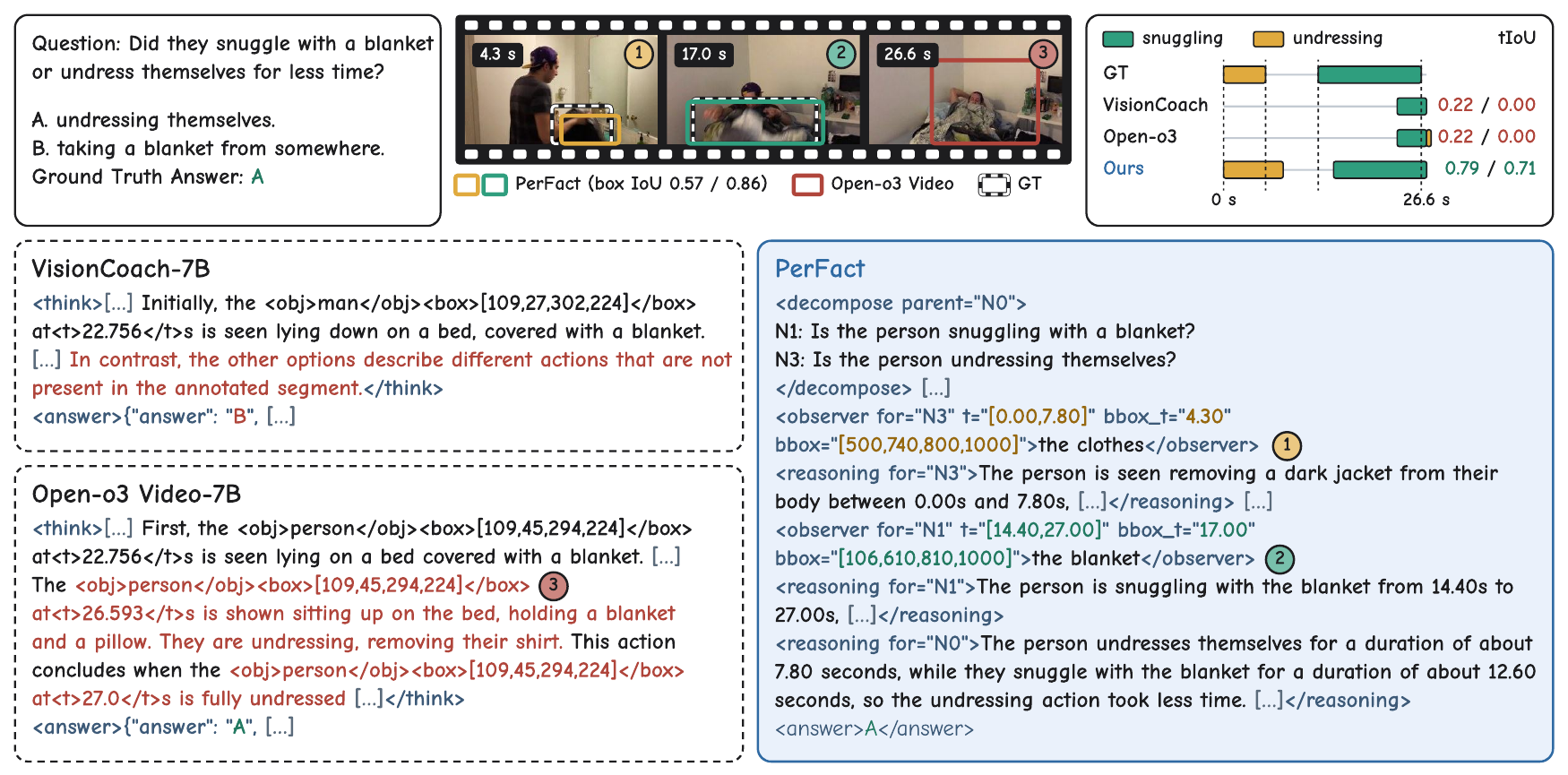}
    \caption{\textbf{Qualitative grounding comparison on the AGQA dataset.} The top panel compares model-reported and annotated spans for both actions and shows tIoU scores. Response excerpts appear below. PerFact grounds each action in a separate observation. Each baseline cites a single late segment for both actions. \textit{Best view in color and zoom in.}}
    \label{fig:qualitative}
    \vspace{-7mm}
\end{figure}
\noindent\textbf{Training and Inference Protocol.}
During training, we sample 32 frames per video to provide richer temporal
context for policy optimization. At inference, we use 16 frames at 336-pixel
resolution and decode greedily for up to 4{,}096 new tokens per response.
Following grounded reasoning work, we use vLLM~\cite{kwon2023efficient}
with identical settings for our model and baseline reruns on out-of-domain
benchmarks. Supplementary Sec.~\ref{app:transfer_protocol} specifies the
inference prompt, output format, and span or tube extraction rules for each
transfer benchmark. Additionally, supplementary Sec.~\ref{app:timing}
details how we measure generated token counts and end-to-end latency.

\subsection{Quantitative Results}

\noindent\textbf{Comparison on AGQA-1000.} Direct inference yields low temporal and spatial F1 on composite questions (Table~\ref{tab:main_results}). \findingone{\textbf{\textit{Finding~1}}} shows that listing reference subquestions improves temporal localization over the complex question alone, and querying them separately improves spatial localization over listing them. Frozen DGR likewise uses one grounding call per model-generated subquestion. Temporal F1 improves on most backbones, with a slight decline on Qwen3.5-9B alongside lower temporal precision. Across all tested backbones, \emph{frozen DGR improves recall for both modalities and raises spatial F1}, with little change in answer accuracy. Additionally, interventions in the node-by-node diagnostic show that editing intermediate answers can change final predictions, with smaller repair gains at greater depths (\findingtwo{\textbf{\textit{Finding~2}}} and \findingtri{\textbf{\textit{Finding~3}}}). On AGQA-1000, the SFT checkpoint leads the baselines in answer accuracy and both evidence F1 scores. It also has a smaller temporal precision--recall gap than frozen DGR on the shared Qwen3-VL-4B backbone. Moreover, GRPO improves answer accuracy and raises precision and recall for both modalities relative to SFT (Table~\ref{tab:main_results}).

\noindent\textbf{Comparison on Other Benchmarks.} \noindent On V-STaR, visual grounding varies more across chain orders than temporal grounding (Table~\ref{tab:vstar}). The benchmark penalizes missing boxes at annotated times, requiring denser box coverage than our training annotations provide. Adding GRPO to SFT improves answer accuracy and the aggregate score across chains (supplementary Table~\ref{tab:stage_wise}). At a matched SFT budget, adding AGQA raises the aggregate score and lowers answer accuracy (supplementary Table~\ref{tab:agqa_supervision}). Additionally, PerFact's lead at the strictest Charades-STA overlap threshold shows that its temporal localization gains extend to precise grounding of held-out free-form queries on unseen videos within the training domain (Table~\ref{tab:charades}). On NExT-GQA, the gains extend to grounded answer accuracy as well as temporal localization (Table~\ref{tab:next_gqa}). Moreover, PerFact leads the listed methods on HC-STVG for sentence-to-tube grounding of people in out-of-domain movie clips (Table~\ref{tab:hcstvg}). 

\subsection{Ablation Study}\label{subsec:ablation}
With a shared SFT checkpoint and decomposition credit enabled, direct per-slot credit improves temporal and spatial F1 and slightly lowers multiple-choice accuracy (Table~\ref{tab:credit_ablation}). Both variants already use evidence scores in the decomposition reward (Eq.~\eqref{eq:decomp}), so the comparison isolates the effect of direct credit to evidence tokens. Additionally, adding decomposition credit when evidence credit is enabled improves localization and answer accuracy. Moreover, with the checkpoint, rewards, and GRPO seed held fixed, per-slot credit achieves the highest temporal and spatial F1 among the tested assignments (Table~\ref{tab:level-credit}). Additionally, Supplementary Tables~\ref{tab:wacc} and~\ref{tab:credit_seeds} report sensitivity to the answer-reward weight on V-STaR and per-seed results, respectively.

\vspace{-2mm}
\subsection{Qualitative Results}\label{subsec:qual_res}

Fig.~\ref{fig:qualitative} shows a duration comparison from AGQA-1000 whose answer follows from the spans of two actions: undressing (0.0-5.5\,s) and snuggling with a blanket (12.4-25.9\,s). In an AGQA-1000 duration comparison, both baselines cite the same late segment and repeat a person box across timestamps. VisionCoach misses undressing and selects a distractor. Open-o3-Video answers correctly and places the start of undressing at the video's end. PerFact decomposes the question by action, grounding undressing and snuggling with a blanket in separate spans and boxing the clothes and blanket, respectively. Its undressing span overshoots the annotated end, and its snuggling span extends beyond the video. The predicted durations preserve the correct ordering and yield the correct answer.
\vspace{-2mm}

\section{Conclusion}
PerFact produces a decomposition, grounded intermediate answers, and a final answer in one response, improving benchmark answer accuracy and question-level evidence scores. Open questions are how often it both answers correctly and grounds all annotated facts, and whether it relies on reported evidence. Moreover, slot credit depends on subquestion matching and annotation coverage and can penalize valid evidence in unannotated modalities. Future work could test denser box annotations on diverse videos, automatically generated tracks and subquestions as supervision for per-slot rewards, and evidence verification before answer revision.

\newpage
\noindent\textbf{LLM Usage Statement.}
We used Claude (Anthropic) and ChatGPT (OpenAI) to assist with writing, editing, and code development. All outputs were reviewed and verified by us, and we take full responsibility for the submitted content.

%% file: supp.tex
\setcounter{section}{0}
\counterwithin{table}{section}
\counterwithin{figure}{section}
\counterwithin{equation}{section}

\section{Details of the Diagnostic Analysis}
\label{app:diagnosis}

\subsection{Protocol}
\label{app:protocol}

Node answers and types come from the AGQA-Decomp graph; a node answer is correct if it contains the gold label (duration nodes are not scored). The model (Qwen3-VL-4B, LoRA rank 32, 16 frames, greedy decoding) answers the nodes one by one from upstream to downstream; an intervened node receives a fixed answer and the rest is regenerated. Corruption flips yes/no answers and replaces objects or actions with another answer option or another object from the same graph. Effects are paired differences with the run (same question and fine-tuning seed; the two seeds are two independent fine-tuning runs), with 95\% CIs from 2,000 bootstrap resamples over videos (10,000 for Fig.~\ref{fig:chain}a and Table~\ref{tab:atomic})

\subsection{Complex versus Atomic Localization}\label{app:atomic}
\begin{table*}[!h]\centering
\caption{\textbf{Complex versus atomic localization.} Per-fact evidence score (points) inside the complex question (C), inside the complex question with its subquestions listed (C+S), and asked alone (A), with paired differences and 95\% bootstrap CIs over videos (10,000 resamples). Upper block: all nodes (spans: 679; boxes: 2,662). \emph{Both stated}: nodes for which both compared settings state evidence of that modality (322 to 2,156 nodes per cell).}
\label{tab:atomic}
\resizebox{\textwidth}{!}{%
    \begin{tabular}{l ccc cc ccc cc}\toprule
        & \multicolumn{5}{c}{Temporal (tIoU)} & \multicolumn{5}{c}{Spatial (box)} \\
        \cmidrule(lr){2-6}\cmidrule(lr){7-11}
        Backbone & C & C+S & A & A$-$C & A$-$(C+S) & C & C+S & A & A$-$C & A$-$(C+S) \\\midrule
        Qwen3-VL-4B & 18.0 & 22.6 & 21.9 & +3.9 [1.7, 6.2] & $-$0.7 [$-$2.5, 1.1] & 9.9 & 10.4 & 14.6 & +4.8 [3.9, 5.7] & +4.2 [3.4, 5.1] \\
        Qwen3-VL-8B & 16.2 & 27.5 & 19.5 & +3.3 [1.0, 5.7] & $-$8.0 [$-$9.9, $-$6.0] & 9.4 & 10.0 & 16.5 & +7.2 [6.1, 8.3] & +6.6 [5.5, 7.7] \\
        Qwen3.5-4B  & 16.4 & 24.5 & 26.2 & +9.8 [7.7, 12.0] & +1.7 [$-$0.1, 3.5] & 9.3 & 15.4 & 17.9 & +8.6 [7.5, 9.8] & +2.5 [1.5, 3.5] \\
        Qwen3.5-9B  & 20.7 & 26.3 & 27.6 & +6.9 [4.6, 9.2] & +1.2 [$-$0.7, 3.2] & 15.8 & 19.4 & 25.0 & +9.2 [7.9, 10.5] & +5.7 [4.3, 7.0] \\\midrule
        \multicolumn{11}{l}{\emph{Both stated}} \\
        Qwen3-VL-4B & & & & +9.1 [6.4, 11.9] & +1.8 [$-$0.2, 3.9] & & & & +5.5 [4.5, 6.5] & +3.9 [3.0, 4.8] \\
        Qwen3-VL-8B & & & & +11.6 [8.1, 15.1] & $-$0.4 [$-$2.6, 1.9] & & & & +10.8 [9.2, 12.4] & +5.4 [4.2, 6.8] \\
        Qwen3.5-4B  & & & & +9.3 [6.8, 11.9] & +0.5 [$-$1.5, 2.5] & & & & +7.4 [5.9, 8.9] & +0.1 [$-$1.0, 1.2] \\
        Qwen3.5-9B  & & & & +10.6 [8.1, 13.2] & +2.2 [0.4, 4.0] & & & & +10.7 [9.2, 12.1] & +2.4 [1.2, 3.6] \\
        \bottomrule\end{tabular}}
\end{table*}
\textbf{Settings.}
\emph{C}: the complex question with its options; its evidence is not tied to facts, so each fact is scored by the best-matching stated item, which favors this setting.
\emph{C+S}: the same prompt followed by the AGQA-Decomp subquestions of the question; in one call, the model answers the question and states evidence for each subquestion by its node id.
\emph{A}: each subquestion alone, one call per node, without the options.
All settings use the same frames, the same nodes and the same scoring.
\emph{Both stated} restricts a comparison to the nodes for which both settings state evidence of that modality.

\textbf{Results.}
Listing the subquestions (C+S) raises the temporal score over C by 4.6--11.3 points across the four backbones (Table~\ref{tab:atomic}). In the all-node comparison between A and C+S, three paired confidence intervals include zero and the fourth favors C+S by 8.0 points on Qwen3-VL-8B. On nodes where both settings state evidence, the Qwen3-VL-8B difference $A-(C+S)$ is $-0.4$ points (95\% CI $[-2.6,1.9]$). In that subset, A exceeds C+S by 2.2 points on Qwen3.5-9B (95\% CI $[0.4,4.0]$).

For spatial localization, listing sub-questions improves scores more on the Qwen3.5 backbones than on the Qwen3-VL backbones. Separate queries improve scores over C+S by 2.5--6.6 points across the four backbones. The paired intervals favor separate queries on three of four backbones in the subset where settings state evidence. Listing subquestions changes answer accuracy by at most 2 percentage points.

\subsection{Correlational Propagation Analysis}
\label{app:correlational}

Before intervening, we test whether errors in perceptual facts co-occur with errors in the reasoning steps that consume them. The unit of analysis is a reasoning node with at least one perceptual node upstream, in the base run. We split these nodes into two groups: all upstream perceptual nodes answered correctly, or at least one answered incorrectly, and compare the accuracy of the reasoning node between the groups. We consider two definitions of ``upstream'': only the perceptual nodes that feed the reasoning node directly, or all perceptual nodes in its upstream subgraph.

\textbf{Why stratify.}
The raw difference is confounded by node type. Errors on perceptual inputs concentrate on easy reasoning nodes (\eg, \textit{Interaction}, ``Is the person \ldots?''), while the error-free group contains many hard temporal nodes (\eg, ``What was the first \ldots?''). We therefore compare the two groups within strata and average the within-stratum differences, weighting each stratum by the size of its smaller group. Stratifying by node type is primary analysis; we also report stratification by depth alone and by node type $\times$ depth.

\begin{table}[h]
\centering
\small
\setlength{\tabcolsep}{3pt}
\caption{\textbf{Correlational propagation analysis.}
Accuracy (\%) of reasoning nodes whose upstream perceptual nodes are all correct (\cmark) or include at least one error (\xmark), in the base run. $n$: node instances pooled over two seeds. $\Delta$: accuracy difference (\cmark$-$\xmark) in points, with 95\% bootstrap CI over videos, without stratification and under three stratification schemes. Node-type stratification is the primary analysis.}
\label{tab:correlational}
\begin{tabular}{lcccc}
\toprule
 & \multicolumn{2}{c}{Direct upstream} & \multicolumn{2}{c}{All upstream} \\
\cmidrule(lr){2-3}\cmidrule(lr){4-5} & \cmark & \xmark & \cmark & \xmark \\
\midrule
$n$                 & 3{,}054 & 392  & 4{,}089 & 663  \\
R-node accuracy     & 79.9    & 75.3 & 72.7    & 69.4 \\
Final accuracy      & 60.8    & 57.7 & 59.6    & 58.8 \\
\midrule
\multicolumn{5}{l}{$\Delta$ R-node accuracy (\cmark$-$\xmark)} \\
\quad No stratification        & \multicolumn{2}{c}{+4.6 [$-$1.8, +10.8]}          & \multicolumn{2}{c}{+3.3 [$-$2.1, +9.1]} \\
\quad Depth                    & \multicolumn{2}{c}{+8.1 [+2.7, +13.7]}            & \multicolumn{2}{c}{+4.1 [$-$1.2, +9.9]} \\
\quad Node type                & \multicolumn{2}{c}{\textbf{+19.7} [+13.9, +25.3]} & \multicolumn{2}{c}{\textbf{+10.7} [+5.6, +16.2]} \\
\quad Node type $\times$ depth & \multicolumn{2}{c}{+19.8 [+14.1, +25.3]}          & \multicolumn{2}{c}{+11.2 [+6.0, +16.4]} \\
\bottomrule
\end{tabular}
\end{table}

Tab.~\ref{tab:correlational} shows that, once node type is controlled, a reasoning node is 19.7 points more accurate when all of its direct perceptual inputs are correct (10.7 points when upstream perceptual nodes are considered). Stratifying by depth alone removes only a small part of the confound, which indicates that node type, not depth, drives the raw comparison. This concerns which nodes tend to be answered wrongly (node types differ in difficulty), not how far an edit travels; the interventions edit the same node in the edited and unedited runs, so this confound does not affect them. Because this analysis is correlational, we use it only as supporting evidence.

\subsection{Oracle Injection of All Intermediate Answers}
\label{app:oracle}

As an upper-bound reference, we inject gold information for all nodes of one kind at once (Tab.~\ref{tab:oracle}). Gold subquestions barely change accuracy, gold grounding adds 2.9 points, and gold answers for all perceptual nodes add 1.0 point, whereas gold answers for all reasoning nodes add 24.1 points. Adding the perceptual answers on top of the reasoning answers changes accuracy little (86.1 vs.\ 86.2). This gap should not be read as an intrinsic difference between node types: reasoning nodes include the aggregation nodes closest to the answer, and injecting them overrides the errors of their entire upstream subgraph. Sec.~\ref{sec:diagnosis} and Appendix~\ref{app:position} therefore compare node types at matched positions.

\begin{table}[h]
\centering
\small
\setlength{\tabcolsep}{4pt}
\caption{\textbf{Oracle injection.} Final accuracy (\%, mean of two seeds) when gold information is given for all nodes of the indicated kind. $\Delta$: paired difference from the node-by-node ``Subquestions (base)'' run, with 95\% bootstrap CI over videos. Differences are computed before rounding.}
\label{tab:oracle}
\resizebox{\columnwidth}{!}{
\begin{tabular}{llcc}
\toprule
Gold information & Generation & Acc. & $\Delta$ \\
\midrule
None                                & one pass     & 59.3 & $-$2.8 [$-$4.3, $-$1.3] \\
Subquestions                        & one pass     & 62.3 & +0.2 [$-$0.4, 0.8] \\
Subquestions (base)                 & node by node & 62.0 & -- \\
\quad + grounding                   & node by node & 64.9 & +2.9 [1.6, 4.1] \\
\quad + perceptual answers          & node by node & 63.1 & +1.0 [$-$0.6, 2.8] \\
\quad + reasoning answers           & node by node & 86.2 & +24.1 [21.7, 26.4] \\
\quad + all answers                 & node by node & 86.1 & +24.0 [21.5, 26.5] \\
\bottomrule
\end{tabular}%
}
\end{table}

\subsection{Position-Controlled Single-Node Interventions}
\label{app:position}

Depth is measured from the final-answer node, whose immediate predecessors are at depth 1. For each question and node, we repair the node if the base run answers it incorrectly, and otherwise apply the control and corrupt interventions. This gives 2{,}388 repair, 11{,}176 control, and 11{,}176 corrupt instances in the depth groups 1, 2, and $\geq3$. To separate node type from position, we define cells by depth, leaf or internal, and number of upstream nodes (0, 1--2, $\geq$3), and average the R$-$P difference over cells that contain both types, weighting by the smaller group. We also regress the effect on node type, depth, $\log(1+\#\text{upstream nodes})$ and fan-out, with question-type fixed effects.

\begin{table}[h]
\centering
\small
\setlength{\tabcolsep}{4pt}
\caption{\textbf{Node type versus graph position.}
Effect of a single-node intervention on final accuracy (points). Top: by depth, P and R pooled. Bottom: reasoning minus perceptual nodes, at matched positions and as a regression coefficient controlling for position. 95\% bootstrap CIs over videos. $^\dagger$Outside common support: perceptual nodes are almost never internal (10 repaired instances), so the regression extrapolates their position effect from reasoning nodes.}
\label{tab:position}
\resizebox{\columnwidth}{!}{
\begin{tabular}{lccc}
\toprule
 & Repair & control & Corrupt \\
\midrule
Depth 1 & +56.5 [52.1, 60.8] & +0.4 & $-$35.0 [$-$38.2, $-$31.9] \\
Depth 2 & +34.0 [27.8, 40.3] & +0.7 & $-$14.0 [$-$17.2, $-$10.7] \\
Depth $\geq$3 & \phantom{0}+7.5 [2.3, 12.3] & +0.7 & $-$10.0 [$-$14.3, $-$5.9] \\
\midrule
\makecell[l]{R$-$P\\matched cells}     & +9.8 [$-$1.4, 21.5] & -- & $-$5.7 [$-$9.3, $-$1.5] \\
\makecell[l]{R$-$P\\regression}        & +16.5 [7.1, 27.0]$^\dagger$ & -- & $-$1.7 [$-$4.8, 1.0] \\
\bottomrule
\end{tabular}%
}
\end{table}

For corruption, where both types cover the same positions, node type is not significant in the regression, while the number of upstream nodes has the largest coefficient ($-$39.9 [$-$48.5, $-$31.2] per unit of $\log(1+n)$). At matched positions, corrupting reasoning nodes causes a 5.7-point larger drop in final-answer accuracy than corrupting perceptual nodes (R$-$P: $-5.7$, 95\% CI $[-9.3,-1.5]$). This matched difference is smaller than the 25-point difference in corruption effects between depth 1 ($-35.0$) and depths $\geq3$ ($-10.0$). 

\subsection{Depth-Set Injection}
\label{app:depthset}

Instead of a single node, we inject gold answers for all nodes at one depth, for perceptual nodes only, reasoning nodes only, or both (Tab.~\ref{tab:depthset}). Specifically, the gain shrinks with depth in every column (24.4, 8.9, 1.6 and $-$0.5 points when all nodes are injected), consistent with the single-node results. Within a depth, perceptual nodes are mostly leaves and reasoning nodes mostly aggregation nodes, so the P and R columns are not matched by position.

\begin{table}[h]
\centering
\small
\setlength{\tabcolsep}{3pt}
\caption{\textbf{Depth-set injection.}
Gain in final accuracy (points) from injecting gold answers for all nodes at one depth, against the base run, with 95\% bootstrap CI over videos.}
\label{tab:depthset}
\begin{tabular}{lccc}
\toprule
Depth & P only & R only & All \\
\midrule
1 & +3.4 [1.1, 5.9] & +27.7 [25.2, 30.1]  & +24.4 [22.0, 26.8] \\
2 & +2.8 [1.0, 4.6] & +10.7 [7.9, 13.7] & +8.9 [6.7, 11.2] \\
3 & $-$0.3 [$-$2.6, 2.1]& +4.5 [1.6, 7.6] & +1.6 [$-$0.3, 3.6] \\
$\geq$4 & $-$0.6 [$-$4.2, 3.2] & 0.0 [$-$3.0, 3.1]  & $-$0.5 [$-$3.7, 2.6] \\
\bottomrule
\end{tabular}
\end{table}

\section{AGQA-Ground and Evaluation Data}
\label{app:data}

\textbf{Source.}
All AGQA-Ground questions, including the held-out AGQA-1000 split, come from the training split of AGQA~\cite{grunde2021agqa} together with their AGQA-Decomp graphs~\cite{gandhi2022measuring}; the videos are Charades videos annotated with the spatio-temporal scene graphs of Action Genome~\cite{ji2020action}. Each subquestion node of a graph is linked to the scene-graph entry it asks about, which yields its evidence: an \emph{action} node receives the annotated span of its action episode, and an \emph{object} node receives every annotated box of its object, each with its time, in coordinates normalized to $[0,1000]$. Nodes that compose other nodes, or that the scene graph does not ground, receive no evidence.

\textbf{Multiple-choice format.}
Yes/no questions keep two options. All other questions have four: the gold answer and three distractors of the same answer type (objects for object questions, actions for action questions).

\textbf{Splits.}
Table~\ref{tab:data_stats} lists the three splits. No question or video of AGQA-1000 appears in the SFT or GRPO data. Questions are sampled with a quota per question type; in the GRPO prompts this keeps the most frequent type, open object questions, at 720 of 3,000.

\begin{table}[t]
\centering\small
\caption{\textbf{AGQA-Ground splits.} The 4,829 SFT traces are the AGQA-Ground portion of the full 27,380-sample SFT mixture described in the main paper.}
\label{tab:data_stats}
\resizebox{\columnwidth}{!}{
\begin{tabular}{lccc}
\toprule
 & SFT traces & GRPO prompts & AGQA-1000 \\
\midrule
Questions        & 4,829 & 3,000 & 1,000 \\
Videos           & 2,679    & 2,067 & 1,000 \\
Question types   & 21    & 21    & 21 \\
Two / four options & 2,864 / 1,965 & 1,522 / 1,478 & 281 / 719 \\
\bottomrule
\end{tabular}%
}
\end{table}

\textbf{Evidence in the GRPO prompts.}
The 3,000 prompts contain 11,846 nodes: 1,443 (12.2\%) carry an annotated span and 5,131 (43.3\%) annotated boxes, with a median of 12 boxes per node. Every prompt has at least one slot, and 2.19 on average. Videos last 32.1\,s on average.

\textbf{Trace synthesis.}
The decomposition, the evidence and every node answer of a trace are copied from the annotations; only the reasoning sentence of each node is written by Qwen3.5-9B~\cite{qwen3.5}, which sees the frames and the annotated trace. A rewritten trace is accepted only if it covers every node, states no answer that differs from the annotation, and cites no time outside the annotated evidence; the remaining 27 traces keep a templated reasoning sentence.

\subsection{Video Overlap Checks and Exclusions}\label{app:decontamination}

We check potential video-level leakage by comparing video identifiers across training and evaluation sets. AGQA and Charades-STA share Charades videos. AGQA has 7,787 training and 1,814 test videos, with disjoint splits. All AGQA-Ground training prompts and AGQA-1000 evaluation samples use AGQA training videos, while training prompts exclude videos from the AGQA development and test splits. Since all 1,334 Charades-STA test videos belong to the AGQA test split, none appears in the training prompts.

For out-of-domain SFT data from Video-R1 chains of thought and STGR grounding samples, we exclude data from Charades, STAR, CLEVRER, PerceptionTest, and Ego4D. Removing Charades and STAR eliminates 6,826 and 6,942 samples from the Video-R1 pool, respectively. We also exclude videos listed in CaST-Bench, V-STaR, and the AGQA sets. NExT-QA samples are drawn from its training split, which does not overlap with NExT-GQA videos.

We further check the final SFT (14,556 videos) and GRPO (2,067 videos) sets against the evaluation sets in Table~\ref{tab:supp_overlap} using normalized video identifiers. For HC-STVG, we match videos by their YouTube identifiers. This post-hoc check includes HC-STVG, which was not blocklisted during data construction. The matching procedure also recovers all 3,171 NExT-QA videos in the SFT set when compared against the NExT-QA video list. As shown in Table~\ref{tab:supp_overlap}, no video in the listed evaluation sets overlaps with either training set.

\begin{table}[t]
\centering
\small
\caption{Video-level overlap between training and evaluation sets.
SFT and GRPO contain 14,556 and 2,067 unique videos, respectively.}
\label{tab:supp_overlap}
\resizebox{\columnwidth}{!}{
\begin{tabular}{lrcc}
\toprule
\textbf{Evaluation set} & \textbf{Videos} &
\multicolumn{2}{c}{\textbf{Training overlap}} \\
\cmidrule(lr){3-4}
& & \textbf{SFT} & \textbf{GRPO} \\
\midrule
AGQA-1000           & 1,000 & 0 & 0 \\
V-STaR              &   732 & 0 & 0 \\
Charades-STA (test) & 1,334 & 0 & 0 \\
NExT-GQA (test)     &   990 & 0 & 0 \\
HC-STVG v2 (test)   & 1,901 & 0 & 0 \\
\bottomrule
\end{tabular}%
}
\end{table}

\subsection{Evaluation Metrics}\label{app:metrics}

\textbf{AGQA-1000.} For each question and evidence modality, let $\hat{\mathcal Z}$ denote the set of predicted evidence items and $\mathcal Z_i^\star$ the reference evidence associated with perceptual node $i$, extracted from the reference evidence tuple $z_i^\star$ (Sec.~\ref{sec:prob_form}). We consider only nodes with available annotations, as defined in Eq.\eqref{eq:set}.
\begin{equation}
\mathcal N
=
\{i:\mathcal Z_i^\star\neq\emptyset\}.
\label{eq:set}
\end{equation}

Let $s(\hat z,z)$ denote the corresponding similarity between a predicted and a reference evidence item, using temporal IoU for spans and box IoU discounted by the timestamp difference for boxes. We first define the best matching score of a prediction $\hat z$ against the reference evidence of node $i$, , as defined in Eq.\eqref{eq:matching}.
\begin{equation}
g_i(\hat z)
=
\max_{z\in\mathcal Z_i^\star}s(\hat z,z).
\label{eq:matching}
\end{equation}

Using this matching score, precision and recall are computed in two complementary directions. Precision evaluates each predicted item against the reference evidence of all annotated nodes, taking its best match. Conversely, recall evaluates each annotated node by finding its best matching predicted
item, as formally defined in Eq.\eqref{eq:pr}.
\begin{equation}
\label{eq:pr}
\begin{aligned}
P
&=
\frac{1}{|\hat{\mathcal Z}|}
\sum_{\hat z\in\hat{\mathcal Z}}
\max_{i\in\mathcal N}g_i(\hat z),\\
R
&=
\frac{1}{|\mathcal N|}
\sum_{i\in\mathcal N}
\max_{\hat z\in\hat{\mathcal Z}}g_i(\hat z).
\end{aligned}
\end{equation}

Questions with no predicted evidence receive zero precision and recall. We average the per-question scores over questions with available reference annotations to obtain the overall precision $P^m$ and recall $R^m$ for each modality. The corresponding F1 score is computed as defined in Eq.~\eqref{eq:f1}.
\begin{equation}
F_1^m
=
\frac{2P^mR^m}{P^m+R^m}.
\label{eq:f1}
\end{equation}

Each maximum is computed independently. The same predicted evidence item can contribute to recall for more than one annotated reference node.

\subsection{Transfer Evaluation Protocol}\label{app:transfer_protocol}
\begin{figure*}
    \centering
    \includegraphics[width=\linewidth]{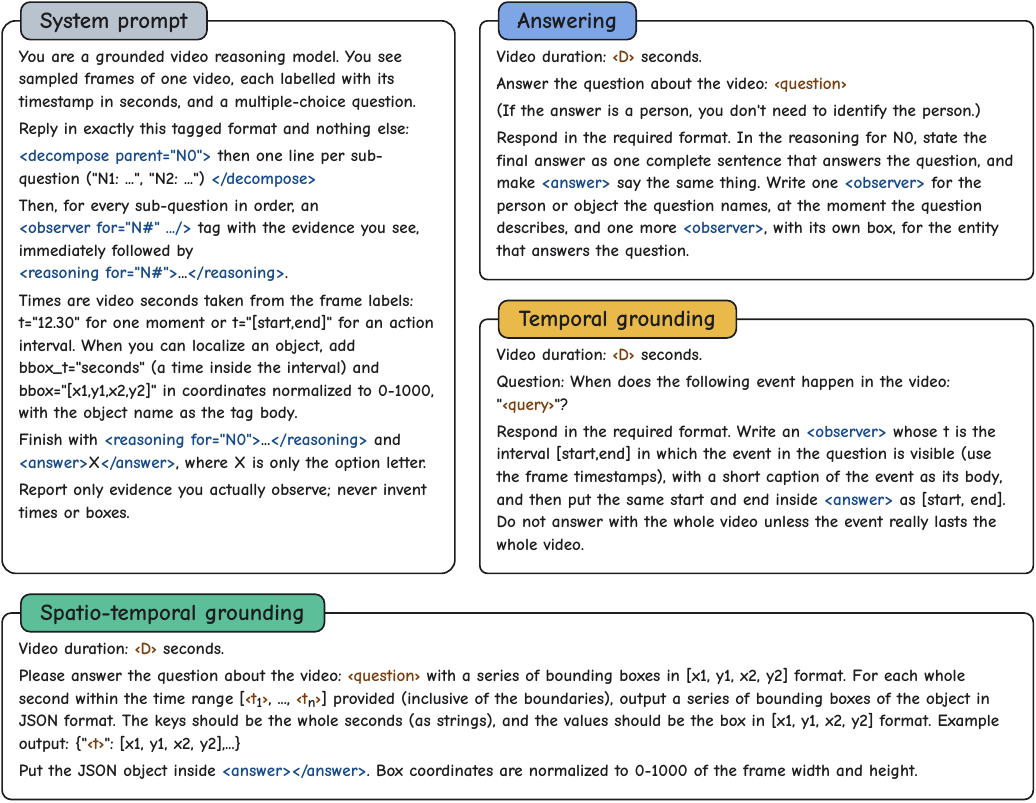}
    \caption{\textbf{Inference prompts for the transfer benchmarks}, reproduced verbatim from our evaluation code; $\langle\cdot\rangle$ marks a field filled per sample. The user message lists the 16 frames, each preceded by its timestamp, and then the task prompt. One representative prompt is shown per task type: answering (V-STaR \emph{what}), temporal grounding (Charades-STA) and spatio-temporal grounding (V-STaR \emph{where}). Answering and temporal grounding keep the system prompt; the spatio-temporal prompt is sent without it. Each task prompt ends with an instruction that states what goes inside \texttt{<answer>}}
    \label{fig:prompting}
\end{figure*}

PerFact answers each transfer-benchmark query in a single call. Each V-STaR sample comprises five separately queried subquestions, as detailed below. Each video is represented by 16 frames whose long side is 336 pixels, and the timestamp of each frame, in seconds, is written before its image. The system prompt of Fig.~\ref{fig:prompting} is kept for answering and temporal grounding, so the response keeps the structure of Sec.~\ref{sec:learned} (\texttt{<decompose>}, \texttt{<observer>}, \texttt{<reasoning>}, \texttt{<answer>}).

\textbf{Baselines.} For the baselines we rerun, we use each model's released weights, system prompt, and output format. Following the main-paper protocol, all models use the same budget of 16 frames with a long side of 336 pixels and greedy decoding with at most 4,096 new tokens. All reruns use vLLM, and predictions are scored with the same metric code. Models built on Qwen2.5-VL state boxes in input-image pixels, which we map back to the original frame.

\textbf{V-STaR.}
We follow the official protocol on 2,094 samples (732 videos). Each sample poses five sub-questions, each a separate call: the shared \emph{what} question, then \emph{when}$\to$\emph{where} in chain~1 and \emph{where}$\to$\emph{when} in chain~2, where the second question of a chain is given the ground truth of the first. The sub-question text is taken verbatim from the official question builders, followed by the task instruction of Fig.~\ref{fig:prompting}.  All outputs are parsed and scored with the official V-STaR evaluation code, including the Qwen2.5-72B judge for the \emph{what} answers (a rating of at least 2 out of 3 counts as correct). For each chain, AM and LGM are the arithmetic and logarithmic geometric means of answer accuracy, mean tIoU and mean vIoU; mAM and mLGM average them over the two chains.

\textbf{Charades-STA.}
We use the test split of 3,720 query--moment pairs over 1,334 videos (none appears in our training data, Table~\ref{tab:supp_overlap}). The question is the template of Fig.~\ref{fig:prompting} (temporal grounding). With one predicted span per query, we report R1@$\{0.3,0.5,0.7\}$, the percentage of queries whose temporal IoU reaches the threshold, and mIoU.

\textbf{NExT-GQA.} We report mean temporal IoU (mIoU), mean intersection over prediction (mIoP), and Acc@GQA, as in the main paper. Acc@GQA requires both a correct answer and temporal IoP of at least 0.5. The video-overlap check covers the 990 test videos listed in Table~\ref{tab:supp_overlap}.

\textbf{HC-STVG.}
We use the v2 test set (1,901 videos) and follow its official evaluation. PerFact writes the span and the per-second boxes of the target inside \texttt{<answer>}, which form the predicted spatio-temporal tube. We report m\_{vIoU} and the percentage of videos with vIoU~$\geq0.3$ and $\geq0.5$.

\subsection{{Inference Cost}}\label{app:timing}
\begin{table}[t]
\centering
\small
\setlength{\tabcolsep}{3.5pt}
\renewcommand{\arraystretch}{0.9}
\scriptsize
\caption{\textbf{Inference cost on NExT-GQA} (200 test questions, a budget of 16 frames with a 336-pixel long side, greedy decoding with at most 4,096 new tokens, one call per question, and vLLM on one RTX~5090). Each model uses its evaluation prompt and output format. Token counts are means per question; input tokens include visual tokens. Latency measures full generation at batch size~1 and excludes video decoding. Throughput uses continuous batching over all 200 questions.}
\begin{tabular}{lccccc}
\toprule
Model & Params & \makecell{Input\\tokens} & \makecell{Output\\tokens} & \makecell{Latency\\(s/q)~$\downarrow$} & \makecell{Throughput\\(q/s)~$\uparrow$} \\
\midrule
Open-o3-Video~\cite{meng2025open} & 7B & 6.3k & 168 & 2.83 & 0.97 \\
VisionCoach~\cite{lee2026visioncoach}   & 7B & 6.3k & 179 & 2.96 & 0.92 \\
Open-o3 + MCoT~\cite{galoaa2026motion}    & 7B & 6.3k & 428 & 5.33 & 0.70 \\
\midrule
PerFact (ours)                   & 4B & \textbf{1.8k} & 302 & \textbf{2.19} & \textbf{3.36} \\
\bottomrule
\end{tabular}
\label{tab:supp_cost}
\end{table}

We measure cost on 200 NExT-GQA test questions drawn once with seed 0. Every model answers each question in one call from at most 16 frames, with the prompt, frame resolution and decoding of its evaluation (Sec.~\ref{app:transfer_protocol}). All runs use vLLM~0.17.1 on one RTX~5090 in bfloat16, with a fresh engine per model and prefix caching and the multimodal processor cache disabled, so no request reuses work from another. Frames are decoded on the CPU beforehand and excluded from the timings. After four warm-up requests, we measure \emph{latency} with each question sent alone (batch size~1, full generation) and \emph{throughput} with all 200 questions submitted at once and served with continuous batching. Token counts are the lengths of the prompt and generated sequences returned by vLLM; input tokens include visual tokens.

Table~\ref{tab:supp_cost} reports the cost of each model. PerFact writes its decomposition, grounded evidence and answer in one response, so it generates more tokens than single-pass grounded reasoners (302 versus 168--179). It is still faster per question (2.19\,s versus 2.83--5.33\,s) and serves 3.5--4.8 times more questions per second. The 4B backbone has a higher measured decoding rate than the 7B baselines (160 versus about 100 tokens/s). The measured input lengths are lower (1.8k versus 6.3k tokens, including visual tokens). These measurements compare complete model configurations under the same budget and nominal resolution; the input-token difference is not attributed to different resolutions. Open-o3 + MCoT adds a second reasoning stage to Open-o3-Video and is the slowest model (428 output tokens, 5.33\,s).

\section{Reward Implementation}
\label{app:reward}

\begin{figure*}[t]
    \centering
    \includegraphics[width=\linewidth]{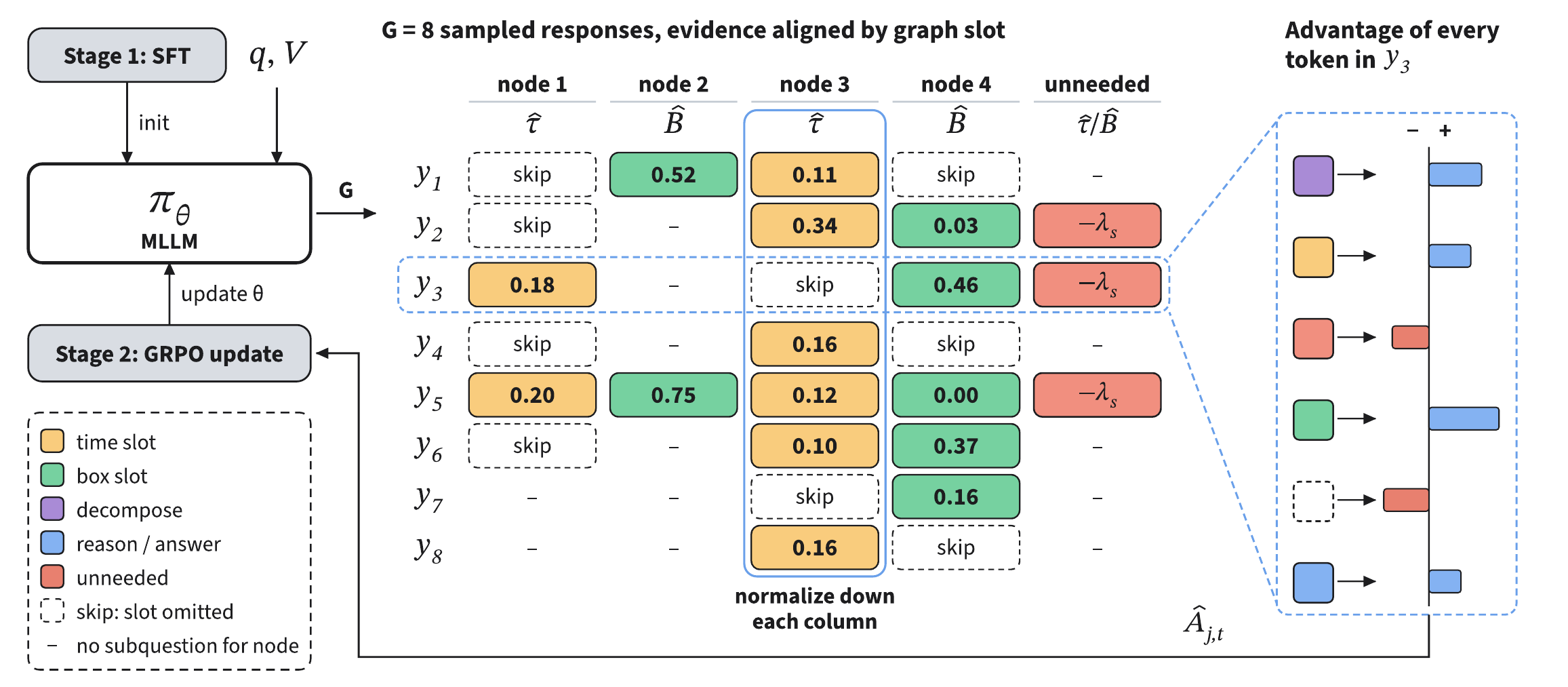}
    \caption{\textbf{Per-slot evidence credit in GRPO.} For each question, GRPO samples $G=8$ responses (rows), whose evidence is aligned by graph slot (columns). Each column is standardized only over responses containing a subquestion matched to its reference node. An omitted annotated modality at a matched node (skip) scores zero; a dash denotes an unmatched node, which is excluded from that column's normalization. Unneeded evidence receives the fixed advantage $-\lambda_s$, with $\lambda_s=1$. Right: the resulting token advantages for $y_3$.} \label{fig:supp_slot_credit}
\end{figure*}
Figure~\ref{fig:supp_slot_credit} illustrates how the slot scores of a GRPO group become token advantages; this section details how a response is parsed and matched to the question graph.
\textbf{Parsing and validity.}
A response is parsed only inside closed tags. Subquestions are the lines \texttt{N$k$: \ldots} of a closed \texttt{<decompose>} block. An \texttt{<observer for="N$k$">} states a span \texttt{t="[s, e]"} with $s<e$, and optionally a box \texttt{bbox="[x1,y1,x2,y2]"} with its time \texttt{bbox\_t} (a point time \texttt{t} is used when \texttt{bbox\_t} is absent). A value that does not parse counts as not stated. Box scoring requires a timestamp supplied by \texttt{bbox\_t} or the point-valued \texttt{t} fallback described above. The schematic observers in main-paper Fig.~5 omit this field; the response excerpts in main-paper Fig.~6 show explicit \texttt{bbox\_t} values.

\textbf{Node matching.}
Each sub-question and each annotated node is reduced to a set of content stems: lower-cased words, stop words removed, each truncated to its first four letters. Similarity of a pair is the Jaccard index of their stem sets. Pairs are sorted by similarity and assigned greedily one-to-one, and a pair is accepted only if its similarity is at least 0.5. One-to-one assignment resolves ambiguity: a sub-question that repeats an earlier one, or that resembles two annotated nodes, is matched at most once, to its most similar free node.

\textbf{Evidence scoring and token credit.} Only responses with a subquestion matched to reference node $i$ enter its slot-normalization set $\mathcal Y_i$. Following the main paper, the first evidence entry for a matched node is scored for each annotated modality. Missing or unparseable annotated evidence contributes zero within that set. At matched nodes, evidence for an unannotated modality or near-duplicate evidence receives the fixed negative advantage $-\lambda_s$, with $\lambda_s=1$. Evidence for unmatched subquestions receives the accuracy advantage. If an annotated modality is omitted at a matched node and a reasoning block exists, its slot advantage is assigned to the opening tokens of that reasoning block. Decomposition tokens receive the planner advantage; remaining reasoning and final-answer tokens receive the accuracy advantage.

\textbf{Matcher sensitivity.} We rescore 24,000 existing GRPO rollout responses by varying the matcher used in the reward computation (Table~\ref{tab:matcher}). Across the tested alternative lexical and S-BERT matchers, at most 0.42\% of evidence advantages change sign, and the Pearson correlation with the training-matcher advantages is at least 0.97. Additionally, the sign flips account for at most 0.17\% of advantage magnitude. The random matching control changes the sign of 28.0\% of the advantages ($r=0.311$).
\begin{table}[t]
\centering\small
\caption{Evidence advantages of GRPO rollouts under alternative matchers, relative to the training matcher (lexical, greedy, 0.5). Flip: advantages that change sign; $r$: Pearson correlation with the training-matcher advantages; Mass: share of advantage magnitude that flips sign.}
\label{tab:matcher}
\resizebox{\columnwidth}{!}{
\begin{tabular}{lccc}
\toprule
Matcher & Flip (\%) & $r$ & Mass (\%)\\
\midrule
Lexical, 0.4 & 0.04 & 0.999 & 0.02\\
Lexical, 0.6 & 0.06 & 0.998 & 0.02\\
Lexical, Hungarian & 0.17 & 0.993 & 0.10\\
S-BERT, 0.6 & 0.22 & 0.990 & 0.11\\
S-BERT, 0.8 & 0.42 & 0.970 & 0.17\\
\midrule
\textit{Random (control)} & \textit{28.0} & \textit{0.311} & \textit{27.4}\\
\bottomrule
\end{tabular}%
}
\end{table}

\subsection{Reward weights}
\label{app:wacc}
We vary the weights of Eq.~\ref{eq:atask}, $r_j = a + (1-a)\,\ell_j$ if $c_j=1$ and $r_j=-(1-a)\,\ell_j$ if $c_j=0$, from our setting $a=0.7$ to $a=0.6$ and $a=0.8$ (i.e., $0.6+0.4\ell_j$ and $0.8+0.2\ell_j$ for correct answers). For each weight setting, we repeat GRPO training from the same SFT checkpoint and evaluate the resulting model on V-STaR (Table~\ref{tab:wacc}). The three settings differ by at most 0.7 mAM and 2.0 mLGM. Each setting uses one seed. These comparisons show limited variation over the tested range, and we retain $a=0.7$.

\begin{table}[!t]
\centering
\vspace{-3mm}
\caption{Ablation on the reward weights of Eq.~(7) on V-STaR (2{,}094 samples, 16 frames). Each row gives the weights as $a / (1-a)$ in $r_j=a+(1-a)\ell_j$ for correct answers. mAM / mLGM: arithmetic / logarithmic geometric mean over the two chains. One seed each.}
\label{tab:wacc}
\begin{tabular}{c cc}
\toprule
$a$ & mAM & mLGM \\
\midrule
0.6 & 38.4 & 52.1 \\
0.7 (ours) & \textbf{39.1} & \textbf{54.1} \\
0.8 & \underline{38.9} & \underline{53.5} \\
\bottomrule
\end{tabular}
\vspace{-7mm}
\end{table}

\subsection{Training Hyperparameters}
PerFact adapts Qwen3-VL-4B-Instruct with LoRA in two stages: supervised fine-tuning (SFT) and GRPO on 3,000 AGQA-Ground prompts. LoRA adapts only the language model (query, key, value, output and MLP), and the SFT adapter is merged into the weights before GRPO starts. Both stages see 32 frames whose long side is 336 pixels and run on four NVIDIA RTX 5090 GPUs. Table~\ref{tab:perfact_hparams} lists the settings.
\begin{table}[t]
\centering
\small
\setlength{\tabcolsep}{5pt}
\renewcommand{\arraystretch}{1.12}
\caption{Training hyperparameters for SFT and GRPO. GRPO performs one policy update per rollout batch, using token-level importance ratios and group-normalized rewards.}
\label{tab:perfact_hparams}
\resizebox{\columnwidth}{!}{
\begin{tabular}{lcc}
\toprule
\textbf{Hyperparameter} & \textbf{SFT} & \textbf{GRPO} \\
\midrule
\multicolumn{3}{l}{\textit{Training configuration}} \\
Training data & 27,380 samples & 3,000 prompts \\
Videos & 14,556 & 2,067 \\
Epochs / optimizer steps & 1 / 1,711 & 1 / 750 \\
Batch size & 16 samples & $4 \times 8$ rollouts \\

\midrule
\multicolumn{3}{l}{\textit{Optimization}} \\
LoRA rank / $\alpha$ & 32 / 64 & 32 / 64 \\
LoRA dropout & 0.05 & 0 \\
Learning rate & $1\times10^{-4}$ & $1\times10^{-5}$ \\
LR schedule & Cosine (floor 0.1) & Cosine \\
Warm-up & 3\% & 3\% \\
Optimizer & \multicolumn{2}{c}{AdamW (weight decay 0)} \\
Gradient clipping & \multicolumn{2}{c}{1.0} \\
Precision & \multicolumn{2}{c}{bfloat16} \\

\midrule
\multicolumn{3}{l}{\textit{GRPO-specific settings}} \\
KL coefficient $\beta$ & -- & 0.04 \\
Clip ratio $\epsilon$ & -- & 0.2 \\
Sampling temperature / top-$p$ & -- & $1.0 / 1.0$ \\
Max. completion length & -- & 768 tokens \\
Reward weight $a$ (Eq.~7) & -- & 0.7 \\

\midrule
Random seed & 0 & 0 \\
\bottomrule
\end{tabular}%
}
\end{table}

\section{Training-stage contributions}
\subsection{Effect of Training Stages}
\begin{table}[!t]
    \centering
    \vspace{-4mm}
    \caption{Stage-wise contribution of supervised fine-tuning and
    reinforcement learning on V-STaR.}
    \label{tab:stage_wise}
    \small
    \resizebox{\columnwidth}{!}{
    \begin{tabular}{lccc}
        \toprule
        \textbf{Setting} & 
        \textbf{Acc.} $\uparrow$ & 
        \textbf{mAM} $\uparrow$ & 
        \textbf{mLGM} $\uparrow$ \\
        \midrule
        Base Qwen3-VL-4B & 52.3 & 28.5 & 36.9 \\
        SFT & 56.9 & 36.2 & 48.0 \\
        \textbf{PerFact (SFT + GRPO)} &
        \textbf{62.2} & \textbf{39.1} & \textbf{54.1} \\
        \midrule
        $\Delta$ Base $\rightarrow$ SFT &
        +4.6 & +7.7 & +11.1 \\
        $\Delta$ SFT $\rightarrow$ GRPO &
        \textbf{+5.3} & \textbf{+2.9} & \textbf{+6.1} \\
        \bottomrule
    \end{tabular}%
    }
    \vspace{-5mm}
\end{table}

 Table~\ref{tab:stage_wise} examines the contributions of SFT and GRPO to V-STaR performance. SFT provides a strong initialization, substantially improving overall performance over the base model, with gains of 7.7 and 11.1 points in mAM and mLGM, respectively. Building on this initialization, GRPO further improves all three metrics, yielding an additional 5.3-point gain in accuracy, alongside improvements of 2.9 and 6.1 points in mAM and mLGM. These complementary gains suggest that SFT establishes the structured fact-grounded response capability, while GRPO further refines the policy through reward-driven optimization, improving both answer accuracy and overall spatio-temporal reasoning performance.

 \begin{table}[!t]
\centering
\small
\setlength{\tabcolsep}{8pt}
\caption{
Effect of AGQA supervision on V-STaR with a matched training budget of 1,711 steps. Both models use 16 frames and vLLM inference.}
\label{tab:agqa_supervision}
\begin{tabular}{lccc}
\toprule
\textbf{Setting} & \textbf{Acc.} $\uparrow$ & \textbf{mAM} $\uparrow$ & \textbf{mLGM} $\uparrow$ \\
\midrule
SFT w/ AGQA & 56.9 & \textbf{36.2} & \textbf{48.0} \\

SFT w/o AGQA & \textbf{60.9} & 34.8 & 47.9 \\
\bottomrule
\end{tabular}
\end{table}

\begin{table}[!t]
\centering
\caption{\textbf{Credit assignment granularity across GRPO seeds} on AGQA-1000 (\%). Same variants, SFT checkpoint and rewards as Table~8; mean $\pm$ standard deviation over two GRPO seeds. Slot-level is PerFact.}
\label{tab:credit_seeds}
\resizebox{\columnwidth}{!}{
\begin{tabular}{lccc}
\toprule
\textbf{Credit Assignment}
& \textbf{MCQ}
& \textbf{Temporal F1}
& \textbf{Spatial F1} \\
\midrule
Response-level
& $66.65{\pm 1.06}$
& $41.30{ \pm 1.42}$
& $27.83{\pm 1.07}$ \\

Part-level
& $66.90{\pm 0.42}$
& $42.08{\pm 0.11}$
& $29.43{\pm 0.14}$ \\

\textbf{Slot-level (Ours)}
& $\mathbf{68.10}{\pm 0.14}$
& $\mathbf{43.14}{\pm 0.83}$
& $\mathbf{30.55}{\pm 0.13}$ \\
\bottomrule
\end{tabular}%
}
\vspace{-5mm}
\end{table}
\subsection{Effect of AGQA Supervision}

We further investigate the effect of AGQA supervision during SFT by comparing the model trained with AGQA against a model trained without AGQA, using a matched training budget of 1,711 steps. Both models are evaluated on V-STaR with 16 frames and vLLM inference. As shown in Table~\ref{tab:agqa_supervision}, removing AGQA supervision improves answer accuracy from 56.9 to 60.9, while slightly reducing mAM from 36.2 to 34.8. The mLGM scores remain nearly identical (48.0 vs. 47.9). These results suggest that AGQA supervision provides additional benefits for grounding quality, while its removal yields higher answer accuracy in this setting.




\section{Credit Assignment Across Seeds}
\label{sec:supp_seeds}

Table~\ref{tab:credit_seeds} repeats the granularity comparison of Table~\ref{tab:level-credit} with a second GRPO seed. For each variant, the run of Table~\ref{tab:level-credit} is complemented by a run that starts from the same SFT checkpoint with the same rewards and differs only in the GRPO seed; we report the mean and standard deviation over the two runs on AGQA-1000. Slot-level credit has the highest mean on all three metrics: 68.10 MCQ accuracy versus 66.65 (response-level) and 66.90 (part-level), 43.14 temporal F1 versus 41.30 and 42.08, and 30.55 spatial F1 versus 27.83 and 29.43. Slot-level credit ranks first on every metric in both runs. Part-level credit is second on all three metrics when averaged over the two seeds; the ordering of response-level and part-level credit can differ within an individual seed. The two-seed means improve as credit becomes finer. The largest total increase from response-level to slot-level credit occurs in spatial F1, from 27.83 to 30.55. Seed variation is largest for response-level credit (standard deviation 1.06--1.42), where one advantage per response mixes the answer signal with evidence slots; slot-level credit varies by at most 0.14 in MCQ Acc. and spatial F1 and by 0.83 in temporal F1. With two seeds per variant, these results show a consistent ranking rather than a significance test.

%% file: content.bib
@inproceedings{lei2020tvqa+,
  title={Tvqa+: Spatio-temporal grounding for video question answering},
  author={Lei, Jie and Yu, Licheng and Berg, Tamara and Bansal, Mohit},
  booktitle={Annual Meeting of the Association for Computational Linguistics (ACL)},
  pages={8211--8225},
  year={2020}
}

@inproceedings{xiao2024can,
  title={Can i trust your answer? visually grounded video question answering},
  author={Xiao, Junbin and Yao, Angela and Li, Yicong and Chua, Tat-Seng},
  booktitle={2024 IEEE/CVF Conference on Computer Vision and Pattern Recognition (CVPR)},
  pages={13204--13214},
  year={2024},
  organization={IEEE}
}

@inproceedings{ren2024timechat,
  title={Timechat: A time-sensitive multimodal large language model for long video understanding},
  author={Ren, Shuhuai and Yao, Linli and Li, Shicheng and Sun, Xu and Hou, Lu},
  booktitle={IEEE/CVF Conference on Computer Vision and Pattern Recognition (CVPR)},
  pages={14313--14323},
  year={2024},
  organization={IEEE}
}

@inproceedings{gao2026omniground,
  title={Omniground: A comprehensive spatio-temporal grounding benchmark for real-world complex scenarios},
  author={Gao, Hong and Wu, Jingyu and Xu, Xiangkai and Xie, Kangni and Zhang, Yunchen and Zhong, Bin and Gao, Xurui and Zhang, Min-Ling},
  booktitle={IEEE/CVF Conference on Computer Vision and Pattern Recognition (CVPR)},
  pages={17588--17597},
  year={2026}
}

@inproceedings{zhang2026cast,
  title={CaST-Bench: Benchmarking Causal Chain-Grounded Spatio-Temporal Reasoning for Video Question Answering},
  author={Zhang, Mingfang and Pan, Jingjing and Kumar, Ashutosh and Saini, Rajat and Erdogan, Mustafa and Yang, Hsuan-Kung and Kang, Caixin and Huang, Yifei and Sato, Yoichi and Kong, Quan},
  booktitle={Proceedings of the IEEE/CVF Conference on Computer Vision and Pattern Recognition (CVPR)},
  year={2026}
}

@inproceedings{lee2026multihopspatial,
  title={Multihopspatial: Multi-hop compositional spatial reasoning benchmark for vision-language model},
  author={Lee, Youngwan and Jang, Soojin and Cho, Yoorhim and Lee, Seunghwan and Lee, Yong-Ju and Hwang, Sung Ju},
  booktitle={European Conference on Computer Vision (ECCV)},
  pages={580--598},
  year={2026},
  organization={Springer}
}

@inproceedings{wang2026time,
  title={Time-r1: Post-training large vision language model for temporal video grounding},
  author={Wang, Ye and Wang, Ziheng and Xu, Boshen and Du, Yang and Lin, Kejun and Xiao, Zihan and Yue, Zihao and Ju, Jianzhong and Zhang, Liang and Yang, Dingyi and others},
  booktitle={Advances in Neural Information Processing Systems (NeurIPS)}, year={2025}
}

@inproceedings{meng2025open,
  title={Open-o3-Video: Grounded Video Reasoning with Explicit Spatio-Temporal Evidence},
  author={Meng, Jiahao and Li, Xiangtai and Wang, Haochen and Tan, Yue and Zhang, Tao and Kong, Lingdong and Tong, Yunhai and Wang, Anran and Teng, Zhiyang and Wang, Yujing and others},
  booktitle={International Conference on Machine Learning (ICML)},
  year={2026}
}

@inproceedings{chen2025grounded,
  title={Grounded multi-hop videoqa in long-form egocentric videos},
  author={Chen, Qirui and Di, Shangzhe and Xie, Weidi},
  booktitle={Proceedings of the AAAI Conference on Artificial Intelligence},
  volume={39},
  number={2},
  pages={2159--2167},
  year={2025}
}

@article{meng2026videozerobench,
  title={Videozerobench: Probing the limits of video mllms with spatio-temporal evidence verification},
  author={Meng, Jiahao and Yue, Tan and Xu, Qi and Wang, Haochen and Ren, Zhongwei and Liu, Weisong and Wang, Yuhao and Zhang, Renrui and Tong, Yunhai and Duan, Haodong},
  journal={arXiv preprint arXiv:2604.01569},
  year={2026}
}

@inproceedings{suris2023vipergpt,
  title={Vipergpt: Visual inference via python execution for reasoning},
  author={Sur{\'\i}s, D{\'\i}dac and Menon, Sachit and Vondrick, Carl},
  booktitle={2023 IEEE/CVF International Conference on Computer Vision (ICCV)},
  pages={11854--11864},
  year={2023},
  organization={IEEE}
}

@inproceedings{mascharka2018transparency,
  title={Transparency by design: Closing the gap between performance and interpretability in visual reasoning},
  author={Mascharka, David and Tran, Philip and Soklaski, Ryan and Majumdar, Arjun},
  booktitle={IEEE/CVF Conference on Computer Vision and Pattern Recognition (CVPR)},
  pages={4942--4950},
  year={2018},
  organization={IEEE}
}

@InProceedings{grunde2021agqa,
    author    = {Grunde-McLaughlin, Madeleine and Krishna, Ranjay and Agrawala, Maneesh},
    title     = {AGQA: A Benchmark for Compositional Spatio-Temporal Reasoning},
    booktitle = {IEEE/CVF Conference on Computer Vision and Pattern Recognition (CVPR)},
    month     = {June},
    year      = {2021},
    pages     = {11287-11297}
}

@inproceedings{yu2023anetqa,
  title={Anetqa: A large-scale benchmark for fine-grained compositional reasoning over untrimmed videos},
  author={Yu, Zhou and Zheng, Lixiang and Zhao, Zhou and Wu, Fei and Fan, Jianping and Ren, Kui and Yu, Jun},
  booktitle={2023 IEEE/CVF Conference on Computer Vision and Pattern Recognition (CVPR)},
  pages={23191--23200},
  year={2023},
  organization={IEEE}
}

@inproceedings{gandhi2022measuring,
  title={Measuring compositional consistency for video question answering},
  author={Gandhi, Mona and Gul, Mustafa Omer and Prakash, Eva and Grunde-McLaughlin, Madeleine and Krishna, Ranjay and Agrawala, Maneesh},
  booktitle={IEEE/CVF Conference on Computer Vision and Pattern Recognition (CVPR)},
  pages={5036--5045},
  year={2022},
  organization={IEEE}
}

@inproceedings{wang2024stair,
  title={STAIR: Spatial-temporal reasoning with auditable intermediate results for video question answering},
  author={Wang, Yueqian and Wang, Yuxuan and Chen, Kai and Zhao, Dongyan},
  booktitle={Proceedings of the AAAI Conference on Artificial Intelligence},
  volume={38},
  number={17},
  pages={19215--19223},
  year={2024}
}

@inproceedings{min2024morevqa,
  title={Morevqa: Exploring modular reasoning models for video question answering},
  author={Min, Juhong and Buch, Shyamal and Nagrani, Arsha and Cho, Minsu and Schmid, Cordelia},
  booktitle={2024 IEEE/CVF Conference on Computer Vision and Pattern Recognition (CVPR)},
  pages={13235--13245},
  year={2024},
  organization={IEEE}
}

@article{fei2024video,
  title={Video-of-thought: Step-by-step video reasoning from perception to cognition},
  author={Fei, Hao and Wu, Shengqiong and Ji, Wei and Zhang, Hanwang and Zhang, Meishan and Lee, Mong-Li and Hsu, Wynne},
  journal={International Conference on Machine Learning (ICML)},
  year={2024}
}

@inproceedings{liao2024align,
  title={Align and aggregate: Compositional reasoning with video alignment and answer aggregation for video question-answering},
  author={Liao, Zhaohe and Li, Jiangtong and Niu, Li and Zhang, Liqing},
  booktitle={IEEE/CVF Conference on Computer Vision and Pattern Recognition (CVPR)},
  pages={13395--13404},
  year={2024},
  organization={IEEE}
}

@inproceedings{liao2025divide,
  title={Divide and conquer: Exploring language-centric tree reasoning for video question-answering},
  author={Liao, Zhaohe and Li, Jiangtong and Sun, Siyu and Liu, Qingyang and Xiao, Fengshun and Li, Tianjiao and Zhang, Qiang and Chen, Guang and Niu, Li and Jiang, Changjun and others},
  booktitle={International Conference on Machine Learning (ICML)},
  year={2025}
}

@inproceedings{tong2024eyes,
  title={Eyes wide shut? exploring the visual shortcomings of multimodal llms},
  author={Tong, Shengbang and Liu, Zhuang and Zhai, Yuexiang and Ma, Yi and LeCun, Yann and Xie, Saining},
  booktitle={2024 IEEE/CVF Conference on Computer Vision and Pattern Recognition (CVPR)},
  pages={9568--9578},
  year={2024},
  organization={IEEE}
}

@article{lin2026perceptionbench,
  title={Perceptionbench: Evaluating atomic visual perception in multimodal large language models},
  author={Lin, Zichao and Xie, Yifeng and Qu, Bowen and Wang, Haiming and Li, Jia and Wu, Haoning and Dong, Yuhao and Yang, Zuhao and Zhu, Jinguo and Lu, Haoyu and others},
  journal={arXiv preprint arXiv:2607.24957},
  year={2026}
}

@inproceedings{wang2026perception,
  title={Perception-aware policy optimization for multimodal reasoning},
  author={Wang, Zhenhailong and Guo, Xuehang and Stoica, Sofia and Xu, Haiyang and Wang, Hongru and Ha, Hyeonjeong and Chen, Xiusi and Chen, Yangyi and Yan, Ming and Huang, Fei and others},
  booktitle={International Conference on Learning Representations (ICLR)},
  volume={2026},
  pages={80502--80530},
  year={2026}
}

@article{qi2025vcr,
  title={Vcr-bench: A comprehensive evaluation framework for video chain-of-thought reasoning},
  author={Qi, Yukun and Zhao, Yiming and Zeng, Yu and Bao, Xikun and Huang, Wenxuan and Chen, Lin and Chen, Zehui and Zhao, Jie and Qi, Zhongang and Zhao, Feng},
  journal={arXiv preprint arXiv:2504.07956},
  year={2025}
}

@inproceedings{jin2026look,
  title={Look Light, Think Heavy: What Multimodal Chain-of-Thought Reasoning Can and Cannot Do},
  author={Jin, Zhuoran and Zhu, Kejian and Yuan, Hongbang and Hao, Yupu and Cao, Pengfei and Chen, Yubo and Liu, Kang and Zhao, Jun},
  booktitle={Annual Meeting of the Association for Computational Linguistics (ACL)},
  pages={8567--8608},
  year={2026}
}

@inproceedings{kancheti2026chain,
  title={Chain-of-Thought Degrades Visual Spatial Reasoning Capabilities of Multimodal LLMs},
  author={Kancheti, Sai Srinivas and Kanade, Aditya Sanjiv and Balasubramanian, Vineeth N and Ganu, Tanuja},
  booktitle={Annual Meeting of the Association for Computational Linguistics (ACL)},
  pages={862--876},
  year={2026}
}

@article{shao2024deepseekmath,
  title={Deepseekmath: Pushing the limits of mathematical reasoning in open language models},
  author={Shao, Zhihong and Wang, Peiyi and Zhu, Qihao and Xu, Runxin and Song, Junxiao and Bi, Xiao and Zhang, Haowei and Zhang, Mingchuan and Li, YK and Wu, Yang and others},
  journal={arXiv preprint arXiv:2402.03300},
  year={2024}
}

@article{feng2026video,
  title={Video-r1: Reinforcing video reasoning in mllms},
  author={Feng, Kaituo and Gong, Kaixiong and Li, Bohao and Guo, Zonghao and Wang, Yibing and Peng, Tianshuo and Wu, Junfei and Zhang, Xiaoying and Wang, Benyou and Yue, Xiangyu},
  journal={Advances in Neural Information Processing Systems (NeurIPS)},
  volume={38},
  pages={99114--99137},
  year={2026}
}

@inproceedings{jiang2026videop2r,
  title={Videop2r: Video understanding from perception to reasoning},
  author={Jiang, Yifan and Wang, Yueying and Zhao, Rui and Parag, Toufiq and Chen, Zhimin and Liao, Zhenyu and Unnikrishnan, Jayakrishnan},
  booktitle={IEEE/CVF Conference on Computer Vision and Pattern Recognition (CVPR)},
  pages={8303--8313},
  year={2026}
}

@article{hurst2024gpt,
  title={Gpt-4o system card},
  author={Hurst, Aaron and Lerer, Adam and Goucher, Adam P and Perelman, Adam and Ramesh, Aditya and Clark, Aidan and Ostrow, AJ and Welihinda, Akila and Hayes, Alan and Radford, Alec and others},
  journal={arXiv preprint arXiv:2410.21276},
  year={2024}
}

@inproceedings{zhang2024llava,
  title={Llava-video: Video instruction tuning with synthetic data},
  author={Zhang, Yuanhan and Wu, Jinming and Li, Wei and Li, Bo and Ma, Zejun and Liu, Ziwei and Li, Chunyuan},
  journal={Transactions on Machine Learning Research},
  year={2024}
}

@inproceedings{ding2026videozoomer,
  title={Videozoomer: Reinforcement-learned temporal focusing for long video reasoning},
  author={Ding, Yang and Lai, Xin and Zhang, Yizhen and Li, Wei and Chu, Ruihang and Yang, Yujiu},
  booktitle={International Conference on Learning Representations (ICLR)},
  volume={2026},
  pages={20087--20111},
  year={2026}
}

@inproceedings{liu2026videotemp,
  title={VideoTemp-o3: Harmonizing Temporal Grounding and Video Understanding in Agentic Thinking-with-Videos},
  author={Liu, Wenqi and Wang, Yunxiao and Ma, Shijie and Liu, Meng and Su, Qile and Zhang, Tianke and Fan, Haonan and Liu, Changyi and Jiang, Kaiyu and Chen, Jiankang and others},
  booktitle={International Conference on Machine Learning (ICML)},
  year={2026}
}

@article{zeng2026video,
  title={Video-o3: Native interleaved clue seeking for long video multi-hop reasoning},
  author={Zeng, Xiangyu and Zhang, Zhiqiu and Zhu, Yuhan and Li, Xinhao and Wang, Zikang and Ma, Changlian and Zhang, Qingyu and Huang, Zizheng and Ouyang, Kun and Jiang, Tianxiang and others},
  journal={arXiv preprint arXiv:2601.23224},
  year={2026}
}

@inproceedings{hu2021lora,
  title={Lora: Low-rank adaptation of large language models},
  author={Hu, Edward J and Shen, Yelong and Wallis, Phillip and Allen-Zhu, Zeyuan and Li, Yuanzhi and Wang, Shean and Wang, Lu and Chen, Weizhu},
  booktitle={International Conference on Learning Representations (ICLR)},
  year={2022}
}

@inproceedings{cheng2026v,
  title={V-star: Benchmarking video-llms on video spatio-temporal reasoning},
  author={Cheng, Zixu and Hu, Jian and Liu, Ziquan and Si, Chenyang and Li, Wei and Gong, Shaogang},
  booktitle={IEEE/CVF Conference on Computer Vision and Pattern Recognition (CVPR)},
  pages={9155--9164},
  year={2026}
}

@article{yuan2026sa2va,
  title={Sa2VA: Marrying SAM2 with MLLM for dense grounded understanding of images and videos},
  author={Yuan, Haobo and Li, Xiangtai and Zhang, Tao and Sun, Yueyi and Huang, Zilong and Xu, Shilin and Ji, Shunping and Tong, Yunhai and Qi, Lu and Feng, Jiashi and others},
  journal={IEEE Transactions on Pattern Analysis and Machine Intelligence},
  year={2026},
  publisher={IEEE}
}

@inproceedings{lee2026visioncoach,
  title={Visioncoach: Reinforcing grounded video reasoning via visual-perception prompting},
  author={Lee, Daeun and Yu, Shoubin and Zhang, Yue and Bansal, Mohit},
  booktitle={European Conference on Computer Vision (ECCV)},
  pages={620--637},
  year={2026},
  organization={Springer}
}

@inproceedings{guo2024trace,
  title={Trace: Temporal grounding video llm via causal event modeling},
  author={Guo, Yongxin and Liu, Jingyu and Li, Mingda and Liu, Qingbin and Chen, Xi and Tang, Xiaoying},
  booktitle={International Conference on Learning Representations (ICLR)},
  year={2024}
}

@article{bai2025qwen3,
  title={Qwen3-vl technical report},
  author={Bai, Shuai and Cai, Yuxuan and Chen, Ruizhe and Chen, Keqin and Chen, Xionghui and Cheng, Zesen and Deng, Lianghao and Ding, Wei and Gao, Chang and Ge, Chunjiang and others},
  journal={arXiv preprint arXiv:2511.21631},
  year={2025}
}

@article{comanici2025gemini,
  title={Gemini 2.5: Pushing the frontier with advanced reasoning, multimodality, long context, and next generation agentic capabilities},
  author={Comanici, Gheorghe and Bieber, Eric and Schaekermann, Mike and Pasupat, Ice and Sachdeva, Noveen and Dhillon, Inderjit and Blistein, Marcel and Ram, Ori and Zhang, Dan and Rosen, Evan and others},
  journal={arXiv preprint arXiv:2507.06261},
  year={2025}
}

@article{zhang2025videollama,
  title={Videollama 3: Frontier multimodal foundation models for image and video understanding},
  author={Zhang, Boqiang and Li, Kehan and Cheng, Zesen and Hu, Zhiqiang and Yuan, Yuqian and Chen, Guanzheng and Leng, Sicong and Jiang, Yuming and Zhang, Hang and Li, Xin and others},
  journal={arXiv preprint arXiv:2501.13106},
  year={2025}
}

@article{qian2024momentor,
  title={Momentor: Advancing video large language model with fine-grained temporal reasoning},
  author={Qian, Long and Li, Juncheng and Wu, Yu and Ye, Yaobo and Fei, Hao and Chua, Tat-Seng and Zhuang, Yueting and Tang, Siliang},
  journal={International Conference on Machine Learning (ICML)},
  year={2024}
}

@article{li2025videochat,
  title={Videochat: Chat-centric video understanding},
  author={Li, KunChang and He, Yinan and Wang, Yi and Li, Yizhuo and Wang, Wenhai and Luo, Ping and Wang, Yali and Wang, Limin and Qiao, Yu},
  journal={Science China Information Sciences},
  volume={68},
  number={10},
  pages={200102},
  year={2025},
  publisher={Springer}
}

@inproceedings{maaz2024video,
  title={Video-chatgpt: Towards detailed video understanding via large vision and language models},
  author={Maaz, Muhammad and Rasheed, Hanoona and Khan, Salman and Khan, Fahad},
  booktitle={Annual Meeting of the Association for Computational Linguistics (ACL)},
  pages={12585--12602},
  year={2024}
}

@inproceedings{ji2020action,
  title={Action genome: Actions as compositions of spatio-temporal scene graphs},
  author={Ji, Jingwei and Krishna, Ranjay and Fei-Fei, Li and Niebles, Juan Carlos},
  booktitle={IEEE/CVF Conference on Computer Vision and Pattern Recognition (CVPR)},
  pages={10233--10244},
  year={2020},
  organization={IEEE}
}

@inproceedings{zeng2025timesuite,
  title={Timesuite: Improving mllms for long video understanding via grounded tuning},
  author={Zeng, Xiangyu and Li, Kunchang and Wang, Chenting and Li, Xinhao and Jiang, Tianxiang and Yan, Ziang and Li, Songze and Shi, Yansong and Yue, Zhengrong and Wang, Yi and others},
  booktitle={International Conference on Learning Representations (ICLR)},
  volume={2025},
  pages={38057--38081},
  year={2025}
}

@inproceedings{zheng2024training,
  title={Training-free video temporal grounding using large-scale pre-trained models},
  author={Zheng, Minghang and Cai, Xinhao and Chen, Qingchao and Peng, Yuxin and Liu, Yang},
  booktitle={European Conference on Computer Vision (ECCV)},
  pages={20--37},
  year={2024},
  organization={Springer}
}

@inproceedings{zhang2023video,
  title={Video-llama: An instruction-tuned audio-visual language model for video understanding},
  author={Zhang, Hang and Li, Xin and Bing, Lidong},
  booktitle={Conference on Empirical Methods in Natural Language Processing (EMNLP)},
  pages={543--553},
  year={2023}
}

@article{luo2026valley,
  title={Valley: Video assistant with large language model enhanced ability},
  author={Luo, Ruipu and Zhao, Ziwang and Yang, Min and Yang, Zheming and Qiu, Minghui and Wei, Zhongyu and Wang, Yanhao and Chen, Cen},
  journal={ACM Transactions on Multimedia Computing, Communications and Applications},
  volume={22},
  number={7},
  pages={1--25},
  year={2026},
  publisher={ACM, New York, NY}
}

@misc{qwen3.5,
    title  = {{Qwen3.5}: Towards Native Multimodal Agents},
    author = {{Qwen Team}},
    month  = {February},
    year   = {2026},
    url    = {https://qwen.ai/blog?id=qwen3.5}
}

@inproceedings{ye2026not,
  title={Not all tokens see equally: Perception-grounded policy optimization for large vision-language models},
  author={Ye, Zekai and Feng, Xiaocheng and Chen, Ruihan and Li, Ziming and Ren, Haoyu and Chen, Kun and Tu, Dandan and Qin, Bing},
  booktitle={Conference on Empirical Methods in Natural Language Processing (EMNLP)},
  pages={34320--34344},
  year={2026}
}

@article{li2026prpo,
  title={PRPO: Perception-Reinforced Policy Optimization via Token-Level Dynamic Advantage Reshaping},
  author={Li, Qiming and Li, Tianlun and Cheng, Xiaolong and Li, Hangyu and Gong, Ruiyan and Niu, Kangning and Jiang, Kaitao and Xu, Mu},
  journal={arXiv preprint arXiv:2606.08708},
  year={2026}
}

@article{jiao2026credit,
  title={Credit Where It is Due: Cross-Modality Connectivity Drives Precise Reinforcement Learning for MLLM Reasoning},
  author={Jiao, Zhengbo and Wang, Shaobo and Zhang, Zifan and Wang, Wei and Zhao, Bing and Wei, Hu and Zhang, Linfeng},
  journal={arXiv preprint arXiv:2602.11455},
  year={2026}
}

@article{tang2021human,
  title={Human-centric spatio-temporal video grounding with visual transformers},
  author={Tang, Zongheng and Liao, Yue and Liu, Si and Li, Guanbin and Jin, Xiaojie and Jiang, Hongxu and Yu, Qian and Xu, Dong},
  journal={IEEE Transactions on Circuits and Systems for Video Technology},
  volume={32},
  number={12},
  pages={8238--8249},
  year={2021},
  publisher={IEEE}
}

@inproceedings{li2024mvbench,
  title={Mvbench: A comprehensive multi-modal video understanding benchmark},
  author={Li, Kunchang and Wang, Yali and He, Yinan and Li, Yizhuo and Wang, Yi and Liu, Yi and Wang, Zun and Xu, Jilan and Chen, Guo and Luo, Ping and others},
  booktitle={IEEE/CVF Conference on Computer Vision and Pattern Recognition (CVPR)},
  pages={22195--22206},
  year={2024}
}

@article{chen2024expanding,
  title={Expanding performance boundaries of open-source multimodal models with model, data, and test-time scaling},
  author={Chen, Zhe and Wang, Weiyun and Cao, Yue and Liu, Yangzhou and Gao, Zhangwei and Cui, Erfei and Zhu, Jinguo and Ye, Shenglong and Tian, Hao and Liu, Zhaoyang and others},
  journal={arXiv preprint arXiv:2412.05271},
  year={2024}
}

@article{bai2025qwen25vl,
  title         = {{Qwen2.5-VL} Technical Report},
  author        = {Bai, Shuai and Chen, Keqin and Liu, Xuejing and Wang, Jialin and Ge, Wenbin and Song, Sibo and Dang, Kai and Wang, Peng and Wang, Shijie and Tang, Jun and Zhong, Humen and Zhu, Yuanzhi and Yang, Mingkun and Li, Zhaohai and Wan, Jianqiang and Wang, Pengfei and Ding, Wei and Fu, Zheren and Xu, Yiheng and Ye, Jiabo and Zhang, Xi and Xie, Tianbao and Cheng, Zesen and Zhang, Hang and Yang, Zhibo and Xu, Haiyang and Lin, Junyang},
  journal       = {arXiv preprint arXiv:2502.13923},
  year          = {2025},
  doi           = {10.48550/arXiv.2502.13923}
}

@article{wang2024hawkeye,
  title={Hawkeye: Training video-text llms for grounding text in videos},
  author={Wang, Yueqian and Meng, Xiaojun and Liang, Jianxin and Wang, Yuxuan and Liu, Qun and Zhao, Dongyan},
  journal={arXiv preprint arXiv:2403.10228},
  year={2024}
}

@inproceedings{guo2025vtg,
  title={Vtg-llm: Integrating timestamp knowledge into video llms for enhanced video temporal grounding},
  author={Guo, Yongxin and Liu, Jingyu and Li, Mingda and Cheng, Dingxin and Tang, Xiaoying and Sui, Dianbo and Liu, Qingbin and Chen, Xi and Zhao, Kevin},
  booktitle={Proceedings of the AAAI conference on artificial intelligence},
  volume={39},
  number={3},
  pages={3302--3310},
  year={2025}
}

@inproceedings{huang2024vtimellm,
  title={Vtimellm: Empower llm to grasp video moments},
  author={Huang, Bin and Wang, Xin and Chen, Hong and Song, Zihan and Zhu, Wenwu},
  booktitle={IEEE/CVF Conference on Computer Vision and Pattern Recognition (CVPR)},
  pages={14271--14280},
  year={2024},
  organization={IEEE}
}

@inproceedings{yan2025task,
  title={Task preference optimization: Improving multimodal large language models with vision task alignment},
  author={Yan, Ziang and Li, Zhilin and He, Yinan and Wang, Chenting and Li, Kunchang and Li, Xinhao and Zeng, Xiangyu and Wang, Zilei and Wang, Yali and Qiao, Yu and others},
  booktitle={2025 IEEE/CVF Conference on Computer Vision and Pattern Recognition (CVPR)},
  pages={29880--29892},
  year={2025},
  organization={IEEE}
}

@inproceedings{zhang2024simple,
  title={A simple llm framework for long-range video question-answering},
  author={Zhang, Ce and Lu, Taixi and Islam, Md Mohaiminul and Wang, Ziyang and Yu, Shoubin and Bansal, Mohit and Bertasius, Gedas},
  booktitle={Conference on Empirical Methods in Natural Language Processing (EMNLP)},
  pages={21715--21737},
  year={2024}
}

@article{qian2024streaming,
  title={Streaming long video understanding with large language models},
  author={Qian, Rui and Dong, Xiaoyi and Zhang, Pan and Zang, Yuhang and Ding, Shuangrui and Lin, Dahua and Wang, Jiaqi},
  journal={Advances in Neural Information Processing Systems (NeurIPS)},
  volume={37},
  pages={119336--119360},
  year={2024}
}

@inproceedings{kahatapitiya2025language,
  title={Language repository for long video understanding},
  author={Kahatapitiya, Kumara and Ranasinghe, Kanchana and Park, Jongwoo and Ryoo, Michael S},
  booktitle={Annual Meeting of the Association for Computational Linguistics (ACL)},
  pages={5627--5646},
  year={2025}
}

@article{yan2026videochat,
  title={Videochat-r1. 5: Visual test-time scaling to reinforce multimodal reasoning by iterative perception},
  author={Yan, Ziang and He, Yinan and Li, Xinhao and Yue, Zhengrong and Zeng, Xiangyu and Wang, Yali and Qiao, Yu and Wang, Limin and Wang, Yi},
  journal={Advances in Neural Information Processing Systems (NeurIPS)},
  volume={38},
  pages={119152--119184},
  year={2026}
}

@inproceedings{galoaa2026motion,
  title={Motion-o: Trajectory-grounded video reasoning},
  author={Galoaa, Bishoy and Moezzi, Shayda and Bai, Xiangyu and Ostadabbas, Sarah},
  booktitle={Advances in Neural Information Processing Systems (NeurIPS)},
  year={2026}
}

@inproceedings{kwon2023efficient,
  title={Efficient memory management for large language model serving with pagedattention},
  author={Kwon, Woosuk and Li, Zhuohan and Zhuang, Siyuan and Sheng, Ying and Zheng, Lianmin and Yu, Cody Hao and Gonzalez, Joseph and Zhang, Hao and Stoica, Ion},
  booktitle={Proceedings of the 29th symposium on operating systems principles},
  pages={611--626},
  year={2023}
}
